\documentclass[pdflatex,sn-mathphys-num]{sn-jnl}

\usepackage{graphicx}%
\usepackage{multirow}%
\usepackage{amsmath,amssymb,amsfonts}%
\usepackage{amsthm}%
\usepackage{mathrsfs}%
\usepackage[title]{appendix}%
\usepackage{xcolor}%
\usepackage{textcomp}%
\usepackage{manyfoot}%
\usepackage{booktabs}%

\usepackage{url}
\usepackage{microtype}
\usepackage{mathtools}
\usepackage{array}

\usepackage{xspace}
\usepackage{booktabs}
\usepackage{amsmath,amssymb,amsthm}

\newcommand{\ie}{i.\,e.\xspace}

\newcommand{\R}{\mathbb{R}}

\newcommand{\WS}{\textnormal{WS}}
\newcommand{\BN}{\textnormal{BN}}
\newcommand{\PL}{\textnormal{PL}}
\newcommand{\PI}{\textnormal{PI}}
\newcommand{\MAE}{\textnormal{MAE}}
\newcommand{\RMSE}{\textnormal{RMSE}}
\newcommand{\Hd}[1]{H$_{#1}$}
\newcommand{\sig}[1]{\rlap{$^{#1}$}}
\newcommand{\SGT}{\textnormal{SGT}}
\newcommand{\IMP}{\textnormal{IMP}}
\newcommand{\TOPO}{\textnormal{TOPO}}
\newcommand{\RS}{\textnormal{RS}}
\newcommand{\CCA}{\textnormal{CCA}}
\newcommand{\MR}{\mathrm{MR}}

\newtheorem{finding}{Finding}

\newcommand{\vBetaEinfReal}{0.23}

\newcommand{\vBetaMaeReal}{1.18}

\newcommand{\vBetaRmseReal}{0.65}
\newcommand{\vBetaRmseSyn}{0.92}

\newcommand{\vBettiMICESphere}{100}
\newcommand{\vBettiMICESwiss}{31}
\newcommand{\vBettiMICETorus}{49}
\newcommand{\vBettiMeanSphere}{3}

\newcommand{\vBettiMedianSphere}{0}

\newcommand{\vBettiNoimputationSphere}{100}

\newcommand{\vBettiRFSphere}{98}

\newcommand{\vBettiRFTorus}{40}

\newcommand{\vBettiTorusMar}{9}
\newcommand{\vBettiTorusMcar}{35}
\newcommand{\vBettiTorusMnar}{7}
\newcommand{\vBettikNNSphere}{94}

\newcommand{\vBettikNNTorus}{30}
\newcommand{\vBetweenFactorMax}{5.3}
\newcommand{\vBetweenFactorMin}{1.9}
\newcommand{\vCcaKeepFive}{65}
\newcommand{\vCcaKeepTen}{41}
\newcommand{\vCcaKeepTwentyFive}{4}
\newcommand{\vCcaRsFiveAboveOne}{10}

\newcommand{\vCcaRsFiveSig}{4}
\newcommand{\vCiMaxEinfHi}{\ensuremath{+0.26}}
\newcommand{\vCiMaxEinfLo}{\ensuremath{-0.24}}
\newcommand{\vCiMaxEinfMax}{\ensuremath{+0.12}}
\newcommand{\vCiMaxEinfMin}{\ensuremath{-0.10}}

\newcommand{\vDRmseMaxMax}{\ensuremath{-0.21}}
\newcommand{\vDRmseMaxMin}{\ensuremath{-0.48}}

\newcommand{\vDRmseWSHzero}{\ensuremath{+0.48}}

\newcommand{\vFiltAllDtmBetaDiff}{\ensuremath{-0.32}}
\newcommand{\vFiltAllDtmBetaDiffHi}{\ensuremath{-0.17}}
\newcommand{\vFiltAllDtmBetaDiffLo}{\ensuremath{-0.45}}
\newcommand{\vFiltAllDtmBetaReal}{0.09}

\newcommand{\vFiltAllDtmRhoRatio}{1.05}
\newcommand{\vFiltAllDtmRhoRatioHi}{1.93}
\newcommand{\vFiltAllDtmRhoRatioLo}{0.73}

\newcommand{\vFiltAllKdBetaDiff}{\ensuremath{-0.32}}
\newcommand{\vFiltAllKdBetaDiffHi}{\ensuremath{-0.13}}
\newcommand{\vFiltAllKdBetaDiffLo}{\ensuremath{-0.48}}
\newcommand{\vFiltAllKdBetaReal}{0.02}
\newcommand{\vFiltAllKdRhoP}{= .72}
\newcommand{\vFiltAllKdRhoRatio}{1.28}
\newcommand{\vFiltAllKdRhoRatioHi}{1.95}
\newcommand{\vFiltAllKdRhoRatioLo}{0.71}
\newcommand{\vFiltAllKdRhoReal}{0.84}
\newcommand{\vFiltAllVrBetaReal}{0.48}

\newcommand{\vFiltCellsN}{216}
\newcommand{\vFiltDtmBetaDiff}{\ensuremath{-0.30}}
\newcommand{\vFiltDtmBetaDiffHi}{\ensuremath{-0.17}}
\newcommand{\vFiltDtmBetaDiffLo}{\ensuremath{-0.45}}

\newcommand{\vFiltDtmBetaSyn}{0.49}

\newcommand{\vFiltDtmRhoRatio}{1.07}
\newcommand{\vFiltDtmRhoRatioHi}{1.81}
\newcommand{\vFiltDtmRhoRatioLo}{0.77}
\newcommand{\vFiltDtmRhoReal}{0.73}
\newcommand{\vFiltDtmRhoSyn}{0.55}
\newcommand{\vFiltEmptyCells}{29}

\newcommand{\vFiltEmptyKdHtwoReal}{8}

\newcommand{\vFiltFriedmanRealP}{< .001}

\newcommand{\vFiltKdBetaDiff}{\ensuremath{-0.39}}
\newcommand{\vFiltKdBetaDiffHi}{\ensuremath{-0.13}}
\newcommand{\vFiltKdBetaDiffLo}{\ensuremath{-0.46}}

\newcommand{\vFiltKdBetaSyn}{0.43}

\newcommand{\vFiltKdRhoRatio}{1.43}
\newcommand{\vFiltKdRhoRatioHi}{2.17}
\newcommand{\vFiltKdRhoRatioLo}{1.17}
\newcommand{\vFiltKdRhoReal}{1.04}
\newcommand{\vFiltKdRhoSyn}{0.99}

\newcommand{\vFiltRhoAboveOneDtm}{5}

\newcommand{\vFiltRhoAboveOneVr}{0}

\newcommand{\vFiltRhoDtmVsVrP}{= .49}

\newcommand{\vFiltRhoKdVsVrP}{= .02}

\newcommand{\vFiltVrBetaSyn}{0.52}

\newcommand{\vFiltVrRhoReal}{0.69}
\newcommand{\vFiltVrRhoSyn}{0.18}
\newcommand{\vFitsEinfN}{15}
\newcommand{\vFitsLowEinf}{6}

\newcommand{\vFitsLowRTwo}{83}
\newcommand{\vFitsN}{216}

\newcommand{\vImpFriedmanDistMaxP}{< .001}

\newcommand{\vImpRFRsSig}{2}

\newcommand{\vImpRankMICE}{3.58}

\newcommand{\vImpRankOTImpute}{4.75}
\newcommand{\vImpRankRF}{1.75}

\newcommand{\vImpRankkNN}{3.81}
\newcommand{\vImpRmseN}{18}

\newcommand{\vImpRmseRankRealHi}{0.78}
\newcommand{\vImpRmseRankRealLo}{0.40}
\newcommand{\vImpRmseRankRealMed}{0.57}
\newcommand{\vImpRmseRankSpearman}{0.90}

\newcommand{\vImpSgtRatioBNMean}{0.92}
\newcommand{\vImpSgtRatioBNRF}{0.80}

\newcommand{\vImpSgtRatioWSMean}{0.55}
\newcommand{\vImpSgtRatioWSRF}{0.38}

\newcommand{\vImpTabcsdiRmseWorseMean}{11}

\newcommand{\vKnnJitterMeasureMax}{0.93}
\newcommand{\vKnnJitterMeasureMin}{0.19}
\newcommand{\vKnnJitterMed}{0.63}
\newcommand{\vKnnJitterN}{18}
\newcommand{\vKnnJitterP}{< .001}

\newcommand{\vMRstarFreshMed}{3.7}

\newcommand{\vMRstarJitterMed}{23.6}
\newcommand{\vMRstarJitterN}{18}
\newcommand{\vMRstarJitterNever}{7}

\newcommand{\vMRstarRSeightyMed}{5.9}

\newcommand{\vMRstarRSninetyMed}{3.0}

\newcommand{\vMRstarRSseventyMed}{8.4}

\newcommand{\vMRstarRealMax}{32.7}
\newcommand{\vMRstarRealMed}{9.7}
\newcommand{\vMRstarRealMin}{3.2}
\newcommand{\vMRstarSynMax}{4.9}
\newcommand{\vMRstarSynMed}{4.6}
\newcommand{\vMRstarSynMin}{2.8}

\newcommand{\vMaskColFortyMax}{80}
\newcommand{\vMaskColFortyMin}{70}

\newcommand{\vMechKnnMarEvenLower}{6}
\newcommand{\vMechKnnMarEvenN}{6}
\newcommand{\vMechKnnMarEvenRatio}{0.80}
\newcommand{\vMechKnnMarHi}{0.85}
\newcommand{\vMechKnnMarLo}{0.55}
\newcommand{\vMechKnnMarLower}{15}
\newcommand{\vMechKnnMarP}{< .001}
\newcommand{\vMechKnnMarRatio}{0.76}

\newcommand{\vMechKnnMnarHi}{1.25}
\newcommand{\vMechKnnMnarLo}{0.79}

\newcommand{\vMechKnnMnarP}{= .68}
\newcommand{\vMechKnnMnarRatio}{0.97}

\newcommand{\vMechRhoRealMcar}{0.58}
\newcommand{\vMechRhoRealMnar}{1.43}

\newcommand{\vMechRmseMarRatio}{1.26}
\newcommand{\vMechRmseMnarRatio}{1.97}

\newcommand{\vMechSgtLowerMin}{14}

\newcommand{\vMechSgtMaxP}{= .002}

\newcommand{\vNoImpKnnForty}{0.98}
\newcommand{\vNoImpKnnOne}{1.72}

\newcommand{\vNoImpN}{18}

\newcommand{\vNoImpWorseThanKnn}{14}

\newcommand{\vPairsSig}{12}

\newcommand{\vRedSpearman}{\ensuremath{-0.63}}
\newcommand{\vRedSpearmanP}{= .01}

\newcommand{\vRhoMannWhitneyP}{= .005}
\newcommand{\vRhoMaxMax}{0.93}
\newcommand{\vRhoMaxMin}{0.79}
\newcommand{\vRhoPIHzero}{0.63}
\newcommand{\vRhoPLHzero}{0.51}
\newcommand{\vRhoRealAboveSynMax}{14}

\newcommand{\vRhoRealMed}{0.73}

\newcommand{\vRhoSynMax}{0.29}
\newcommand{\vRhoSynMin}{0.18}
\newcommand{\vRhoWSHzero}{0.46}
\newcommand{\vRqfourKnnSpearman}{\ensuremath{-0.79}}
\newcommand{\vRqfourKnnSpearmanP}{< .001}

\newcommand{\vRqfourOtherN}{8}
\newcommand{\vRqfourOtherSpearman}{\ensuremath{-0.48}}

\newcommand{\vRqfourPartial}{\ensuremath{-0.59}}
\newcommand{\vRqfourPartialP}{= .03}

\newcommand{\vRqfourTSN}{7}
\newcommand{\vRqfourTSSpearman}{\ensuremath{-0.50}}

\newcommand{\vRqfourTwonnSpearman}{0.35}
\newcommand{\vRqfourTwonnSpearmanP}{= .21}
\newcommand{\vSeedN}{5}
\newcommand{\vSeedSEMax}{10}
\newcommand{\vSeedSEMin}{2}
\newcommand{\vSensKdRhoMax}{1.43}
\newcommand{\vSensKdRhoMin}{1.28}
\newcommand{\vSgtJitterMax}{0.91}
\newcommand{\vSgtJitterMin}{0.75}

\newcommand{\vSgtRsFiveMax}{1.16}
\newcommand{\vSgtRsFiveMin}{0.53}

\newcommand{\vSgtRsFortyBNMax}{1.5}
\newcommand{\vSgtRsFortyBNMin}{1.4}

\newcommand{\vSgtRsFortyWSMax}{9.2}
\newcommand{\vSgtRsFortyWSMin}{6.4}

\newcommand{\vSpreadBNMax}{1.32}
\newcommand{\vSpreadBNMed}{0.80}
\newcommand{\vSpreadBNMin}{0.26}

\newcommand{\vSpreadDrawsMin}{10}

\newcommand{\vSpreadWSMed}{0.64}

\newcommand{\vSweepAboveOne}{17}

\newcommand{\vSweepDtmBetaRealMax}{0.28}
\newcommand{\vSweepDtmBetaRealMin}{0.00}
\newcommand{\vSweepDtmBetaSynMax}{0.50}
\newcommand{\vSweepDtmBetaSynMin}{0.31}
\newcommand{\vSweepKdBetaRealMax}{0.46}
\newcommand{\vSweepKdBetaRealMin}{0.21}

\newcommand{\vSweepKdBetaSynMin}{0.36}
\newcommand{\vSweepKdSilvermanReal}{0.51}
\newcommand{\vSweepKdSilvermanSyn}{0.55}

\newcommand{\vSweepN}{27}

\newcommand{\vSweepSlopeFactor}{3.3}
\newcommand{\vSweepSlopeP}{< .001}
\newcommand{\vSweepSpearman}{\ensuremath{-0.93}}
\newcommand{\vSweepSpearmanP}{< .001}

\newcommand{\vSynRhoMax}{0.67}

\newcommand{\vSynSlowerRmse}{10}

\newcommand{\vTauBelowTenth}{95}
\newcommand{\vTauMax}{0.36}
\newcommand{\vTauMed}{0.023}
\newcommand{\vTauMedOne}{0.028}

\newcommand{\vTauMedTwo}{0.011}
\newcommand{\vTauMedZero}{0.040}
\newcommand{\vTauN}{2322}

\newcommand{\vTradeoffDsHi}{\ensuremath{-0.17}}
\newcommand{\vTradeoffDsLo}{\ensuremath{-0.74}}
\newcommand{\vTradeoffDsMed}{\ensuremath{-0.38}}
\newcommand{\vTradeoffDsN}{15}
\newcommand{\vTradeoffDsNeg}{12}
\newcommand{\vTradeoffDsP}{= .009}

\providecommand{\burl}[1]{\url{#1}}

\begin{document}

\title[Robustness of Persistent Homology Under Imputation]{The Robustness of Persistent Homology Under Imputation-Induced Perturbations}

\author*[1,2]{\fnm{Marcel} \sur{Nöhre}}\email{noehre@cs.uni-kassel.de}

\author[3]{\fnm{Tom} \sur{Hanika}}\email{tom.hanika@ismll.de}

\affil*[1]{\orgdiv{Knowledge \& Data Engineering Group (KDE)},\break \orgname{University of Kassel}, \orgaddress{\city{Kassel}, \country{Germany}}}

\affil[2]{\orgdiv{Interdisciplinary Research Center for Information Systems Design (ITeG)},\break \orgname{University of Kassel}, \orgaddress{\city{Kassel}, \country{Germany}}}

\affil[3]{\orgdiv{Information Systems and Machine Learning Lab (ISMLL)},\break \orgname{University of Hildesheim}, \orgaddress{\city{Hildesheim}, \country{Germany}}}

\abstract{Topological Data Analysis is regularly applied to real-world data, which is often incomplete and requires missing-data handling, such as imputation. Although topological summaries are theoretically stable under small perturbations, the effects of imputation remain largely unexplored. We evaluate imputation methods across missingness mechanisms and rates, filtrations, distances, and homological dimensions \Hd{0}--\Hd{2} on synthetic manifolds and real-world OpenML datasets, comparing the topological error with reference perturbations of known type and size. On real-world data, we find a stability--sensitivity trade-off. For $k$NN imputation under a MAR mask, the bottleneck and $L^2$ landscape distances in \Hd{1} and \Hd{2} grow more slowly than the root-mean-square imputation error, consistent with the growth of the largest point displacement. However, the bottleneck distance barely separates good from naive imputation, whereas the Wasserstein distance grows faster and separates them clearly. Feature redundancy correlates with topological preservation, as a controlled synthetic experiment confirms. Moreover, $k$NN imputation alters the topology less than unstructured noise of equal size, and, for the masks studied, the topological error does not track the imputation error across mechanisms. Finally, with smoothing parameters fixed a priori, the topological error grows significantly more slowly under distance-to-a-measure and kernel-distance filtrations than under Vietoris--Rips on real-world data, but not on synthetic manifolds, likely at the cost of reduced sensitivity to imputation quality.}


\maketitle

\section{Introduction}
\label{sec:intro}
Missing data is a common challenge in data analysis. Values may be missing due to sensor failures, transcription errors, nonresponse, or privacy constraints, and the reasons for missingness matter. Imputation addresses this by replacing missing entries with plausible estimates derived from the observed data, preserving sample size while aiming to retain the data structure. Persistent homology captures the shape of (metric) data by tracking topological features across scales and distinguishing persistent structures from noise~\citep{Zomorodian2005}. It is frequently used in neuroscience and biology~\citep{Gardner2022} and increasingly combined with machine learning~\citep{Zang2026}. However, missing entries leave some distances undefined, so the data must first be reconstructed, for example by imputation.

Despite the prevalence of both methods, the impact of imputation on the recovered topology has received limited attention.  The stability theorem bounds changes in persistence diagrams by the input perturbation~\citep{Cohen2007}, but this does not ensure practical robustness. Systematic missingness biases imputation errors~\citep{Little2002}, and it is unclear how much they distort the topology, for instance whether they create or erase the loops that downstream conclusions rest on.

In this work, we evaluate nine imputation methods and an imputation-free baseline across eighteen datasets (fifteen from OpenML and three synthetic manifolds) under the three most common missingness mechanisms (MCAR, MAR, MNAR) and missing rates ranging from 1\% to 40\%. We assess their impact on persistence diagrams using three different filtrations and address the following research questions:
\begin{description}
\item[RQ1: Reference scale.] At what missing rate does a shuffled reference distort the topology more than sampling noise?
\item[RQ2: Imputation.] Which imputation methods preserve the topological structure best?
\item[RQ3: Growth.] How does topological error grow relative to raw imputation error, and at what sensitivity?
\item[RQ4: Dataset properties.] Is feature redundancy associated with topological \mbox{preservation}?
\item[RQ5: Mechanism.] Do mechanisms affect topological and raw imputation error the same way?
\item[RQ6: Filtration.] Are weighted filtrations more robust to imputation-induced \mbox{perturbations} than standard Vietoris--Rips?
\end{description}

We contribute a systematic benchmark of persistent homology under imputation-induced perturbations, compare the resulting topological error with six reference perturbations of known type and size, and analyze how this error scales with the raw imputation error and with the largest point displacement, which appears in the stability bound. (RQ1) Under our MAR mask and below a strongly dataset-dependent break-even rate (median \vMRstarSynMed\% on the manifolds and \vMRstarRealMed\% on real-world data), filling the gaps with shuffled true values changes the topology no more than removing 20\% of the points. $k$-nearest-neighbor ($k$NN) imputation changes it less than unstructured noise of the same size. (RQ2) Random Forest preserves topology best; MICE and $k$NN follow but are not significantly better than simple imputers. (RQ3) On real-world data, in dimensions one and two, the bottleneck distance and the $L^2$ distance between persistence landscapes grow more slowly than the root-mean-square imputation error, at roughly the rate of the largest point displacement. The Wasserstein distance and the $L^2$ distance between persistence images grow at about the RMSE rate in \Hd{1} and faster in \Hd{0}. Slower growth comes with lower sensitivity. (RQ4) Topology is better preserved when features are more redundant, both across real-world datasets and in a controlled synthetic sweep. (RQ5) For $k$NN and our mask implementations, the topological error does not follow the raw imputation error: RMSE is highest under MNAR, whereas the topological error is lowest under MAR and does not differ significantly between MNAR and MCAR. (RQ6) On real-world data, the topological error grows much more slowly under the distance-to-a-measure and kernel-distance filtrations than under Vietoris--Rips. This is an effect of the smoothing scale rather than the filtration family. The kernel distance tends to lose sensitivity, and the distance-to-a-measure may as well.

\section{Persistent Homology}
\label{sec:ph}
We use the standard notation of persistent homology~\citep{Edelsbrunner2010}. Let $X \coloneqq \{ x_1, \ldots, x_n \} \subseteq \R^d$ be a finite point cloud. A \emph{filtration} is a nested family of simplicial complexes $K_s \subseteq K_t$ ($s \leq t$) on the vertices $X$, given by the value $f(\sigma)$ at which each simplex $\sigma$ is added. The \emph{Vietoris--Rips} filtration adds each simplex at its diameter, $f_X(\sigma) \coloneqq \max_{x_i, x_j \in \sigma} \lVert x_i - x_j \rVert_2$, rather than half of it, following Ripser and giotto-tda; the two weighted filtrations we compare it with are defined in Section~\ref{sec:setup}. For $\ell \in \{0, 1, 2\}$, the \emph{persistence diagram} $D_\ell(X)$ is the multiset of pairs $(b, d)$ of the filtration values at which an $\ell$-dimensional homology class (a connected component, a loop, or a void) is born and dies, with $b < d$; $d - b$ is its \emph{persistence}. We write $D(X)$ when the dimension is clear from the context.

For diagrams $D, D'$, $p \geq 1$, and a ground metric $\lVert \cdot \rVert_q$ on $\R^2$, the \emph{$p$-Wasserstein distance} is
$$
d_{W_p}(D, D') \coloneqq \Bigl( \inf_{\gamma} \sum_{u \in D \cup \Delta} \lVert u - \gamma(u) \rVert_q^{\,p} \Bigr)^{1/p} \enspace ,
$$
where the infimum runs over all bijections $\gamma \colon D \cup \Delta \to D' \cup \Delta$ and $\Delta \coloneqq \{ (t, t) \}$ is the diagonal. The \emph{bottleneck distance} $d_B(D, D') \coloneqq \inf_{\gamma} \sup_{u} \lVert u - \gamma(u) \rVert_\infty$ is the limiting case where $p \to \infty$, with $q = \infty$. Matching a feature $(b, d)$ to $\Delta$ costs its distance to the diagonal, which is $(d - b)/2$ under $\lVert \cdot \rVert_\infty$ and $(d - b)/\sqrt{2}$ under $\lVert \cdot \rVert_2$, so diagrams of different sizes can be compared. We write \WS\ for $d_{W_1}$ with $q = 2$ and \BN\ for $d_B$.

Since the space of diagrams lacks a linear structure~\citep{Hensel2021}, we also compare two vectorizations. The \emph{persistence landscape}~\citep{Bubenik2015} turns each $(b, d)$ into a tent function $\Lambda_{(b, d)}(t) \coloneqq \max \{ 0, \min(t - b, \, d - t) \}$ and keeps, at every $t$, the sorted heights $\lambda_1(t) \geq \lambda_2(t) \geq \cdots$. The \emph{persistence image}~\citep{Adams2016} instead blurs every feature with a Gaussian of uniform weight and samples it on a grid, giving a fixed-length vector $I \in \R^N$. \PL\ and \PI\ denote the $L^2$ distances $( \int_{\R} \lvert \lambda_1(t) - \lambda'_1(t) \rvert^2 \, dt )^{1/2}$ and $\lVert I - I' \rVert_2$ between the first landscapes and between the images of $D$ and $D'$.

For a point cloud $X$ and its reconstruction $\widehat{X} \coloneqq \{ \widehat{x}_1, \ldots, \widehat{x}_n \}$ with the same index set, let $e_\infty \coloneqq \max_i \lVert x_i - \widehat{x}_i \rVert_2$ be the largest displacement of a single point. Since every pairwise distance changes by at most $2 e_\infty$, the Vietoris--Rips filtrations of $X$ and $\widehat{X}$, viewed as functions on the same full simplex, differ by at most $2 e_\infty$. The stability theorem~\citep{Cohen2007, Chazal2009, Chazal2014} gives $d_B ( D(X), D(\widehat{X}) ) \leq 2 e_\infty$. Since every diagram is divided by the diameter of the original cloud, the bound becomes $2 e_\infty / \operatorname{diam}(X)$. We truncate both filtrations at the same value and set the death of surviving features to it (Appendix~\ref{subsec:implementation}). This clamping is 1-Lipschitz on diagrams and preserves the bound.

For $p < \infty$, $d_{W_p}$ is bounded by the $p$-norm of the perturbation over all simplices~\citep{Skraba2025} or by a space-dependent constant~\citep{CohenSteiner2010}. Thus, \BN\ is controlled by the largest point displacement, whereas \WS\ accumulates the perturbations across simplices. In the following, we refer to \BN\ and \PL\ as \emph{max-type} and to \WS\ and \PI\ as \emph{sum-type} measures. Persistence landscapes inherit the bottleneck bound, $\lVert \lambda_1 - \lambda'_1 \rVert_\infty \leq d_B$~\citep{Bubenik2015}, so \PL\ on a grid of length $T$ is bounded by $\sqrt{T}\, d_B$. Independently of the perturbation, $d_B(D, D')$ is at most half the largest persistence in $D$ or $D'$, because every feature can be matched to the diagonal, and the same cap holds for $\lVert \lambda_1 - \lambda'_1 \rVert_\infty$. On diagrams of short-lived features, \BN\ and \PL\ therefore saturate however large the perturbation is. Persistence images are stable in $d_{W_1}$ only when the weights vanish on the diagonal~\citep{Adams2016}. With uniform weights, every feature contributes equally, so \PI\ behaves more like a sum-type measure.

\section{Related Work}
\label{sec:related}
The stability theorem for persistent homology bounds the change in a persistence diagram by the size of the perturbation to the input function~\citep{Cohen2007}. It was later extended to the $p$-Wasserstein metrics~\citep{CohenSteiner2010, Skraba2025} and generalized to an algebraic stability theorem for persistence modules~\citep{Chazal2009, BauerLesnick2015, Chazal2016}. It also holds for vectorized summaries~\citep{Bubenik2015, Adams2016, Bubenik2026} and supports statistical methods for persistence diagrams~\citep{Mileyko2011, Fasy2014}. However, under the Vietoris--Rips filtration, a single outlier can shift the scale at which features are born, introducing loops that do not exist or erasing real ones~\citep{Hoefgeest2026, Buchet2016}. In practice, the stability theorem guarantees less than it appears to, since it is tied to the chosen filtration and holds only in the worst case~\citep{Damrich2024, Turkes2021}, and persistence diagrams become unreliable in high dimensions with few samples and high noise~\citep{Hiraoka2026, Sansford2026}.

As a robust alternative, the distance-to-a-measure replaces the empirical distance by an average over the $k$ nearest neighbors, so that no single point dominates and the diagrams are provably stable under outliers~\citep{Chazal2011}. The kernel distance does the same through a kernel embedding with a smooth bandwidth~\citep{Phillips2013}. Both are used as weighted Rips complexes~\citep{Anai2018, Buchet2016} with known confidence sets~\citep{Chazal2018}. Others use robust distances and diagram estimators~\citep{Vishwanath2025, Fernandez2023, Damrich2024, Mahato2025, Stolz2023, Dakurah2025}, or multiparameter and sparse filtrations~\citep{BlumbergLesnick2024, Alonso2025, Blaser2025, MishraMotta2023, Clemot2025}.

Persistent homology is applied to incomplete data through single imputation (mean or $k$NN)~\citep{Schwertner2023, Blair2022, Chulian2023}, interpolation of time-series and neural data~\citep{NessCohn2021, Hermansen2024}, or by incorporating domain-specific knowledge~\citep{Kissi2025, Kumar2024}. Others impute missing values directly in persistence image space~\citep{Myers2023}. Robustness is usually assessed through downstream accuracy~\citep{TranDinh2026} or for a single imputation method~\citep{NessCohn2021}, while only a few studies directly examine persistence diagrams, showing that imputation can introduce spurious features in delay embeddings~\citep{Dakurah2024} or erase genuine features of reconstructed attractors under random missingness~\citep{Antosh2026}. Imputation benchmarks typically compare methods by reconstruction error or downstream accuracy~\citep{Jager2021, Jarrett2022}, while studies of persistent homology focus on the geometric and topological properties it captures~\citep{Turkes2022}. To our knowledge, no study has systematically examined how imputation affects persistence diagrams across imputation methods, missingness mechanisms and rates, filtrations, and diagram distances, or compared the change with reference perturbations of known type and size.
\section{Experimental Setup}
\label{sec:setup}
Every dataset we study is complete, so its point cloud $X \in \R^{n \times d}$ with rows $x_1, \dots, x_n$ serves as the reference topology. We hide entries with a binary mask $M \in \{0, 1\}^{n \times d}$, where $M_{ij} = 0$ marks a hidden entry, and reconstruct $X$ with an imputation operator, so that $\widehat{X} \odot M = X \odot M$. For each setting, filtration, and homological dimension, we measure two errors: the imputation error $d_{\IMP}$ of $\widehat{X}$ against $X$ in coordinate space, and the topological error $d_{\TOPO}$ of $D(\widehat{X})$ against $D(X)$ in persistence.

We use two families of datasets (Table~\ref{tab:datasets} in Appendix~\ref{subsec:data}). The first is synthetic~\citep{scikittda2019}: three manifolds with known topology (torus, sphere, Swiss roll), each sampled as 1000 points in $\R^3$ and embedded in $\R^{20}$ using a seeded random rotation. Thus, every feature is a linear combination of the three intrinsic coordinates. The second is real-world: from OpenML~\citep{OpenML2013, OpenMLPython2019}, we select the latest versions of active datasets with 8--50 numeric features and 500--5000 instances and no missing values or symbolic features, and exclude non-numeric or categorical features, duplicates, and the synthetic Friedman and MA-BBOB generators. After dropping target, label, and date columns, 15 datasets remain, with 508--5000 points and 7--20 analyzed features (Appendix~\ref{subsec:implementation}). All datasets are $z$-scored feature-wise to prevent features with larger scales from dominating distances. All errors are computed on this normalized scale, while the imputers estimate their standardization from the observed entries only.

We mask each dataset under three mechanisms~\citep{Mangussi2025, Santos2019}, following the standard taxonomy~\citep{Rubin1976, Little2002}. Under \emph{Missing Completely at Random} (MCAR), the masking is independent of all values; under \emph{Missing at Random} (MAR), it depends only on observed coordinates; and under \emph{Missing Not at Random} (MNAR), it depends on the hidden values themselves. We apply each mechanism at missing rates $\MR \in \{ 5\%, 10\%, 25\% \}$. For error growth and break-even rates, we add 13 missing rates from 1\% to 40\% under MAR. Here, $\MR$ is the share of all entries. As about half of the features are masked, these lose \vMaskColFortyMin--\vMaskColFortyMax\% of their values at 40\% (Appendix~\ref{subsec:implementation}). MAR masks a feature in the rows where its most correlated partner takes its lowest values, MNAR masks each selected feature at its own lowest values, and MCAR masks uniformly at random.

We compare nine imputation methods~\citep{scikit-learn2011, Seabold2010}, grouped by how much information they draw on to fill a gap (Table~\ref{tab:imputers}). The first group fills entries from simple statistics (Constant, Mean, Median), the second models each feature from the others ($k$NN~\citep{Batista2003}, Random Forest~\citep{Stekhoven2011}, MICE~\citep{VanBuuren2011}), and the third learns the joint distribution with neural networks or optimal transport (GAIN~\citep{Yoon2018}, TabCSDI~\citep{Zheng2022}, OT-Impute~\citep{Muzellec2020}). The Constant imputer fills in 0, the mean of the complete $z$-scored data, which is unavailable in practice. All hyperparameters are fixed and untuned (Appendix~\ref{subsec:implementation}). In particular, $k$NN averages $k = \lfloor \sqrt{n} \rfloor$ neighbors (22--70 here), and MICE contributes a single stochastic draw, whereas $k$NN and Random Forest return conditional means.

Our baseline is Vietoris--Rips (VR), which we compare with two weighted Rips filtrations~\citep{Anai2018} that use the same Euclidean distances but add each point $x_i$ at the value $f(x_i)$ of a density-aware function $f$ and, for $t \geq f(x_i)$, assign it a ball of radius $(t^2 - f(x_i)^2)^{1/2}$, so that points in sparse regions are added late~\citep{Chazal2018}. For the \emph{distance-to-a-measure} (DTM)~\citep{Chazal2011}, $f$ is the empirical DTM over the $k = \lceil m n \rceil$ nearest neighbors, with smoothing scale $m = 0.05$~\citep{Chazal2018}.

For the \emph{kernel distance} (KD)~\citep{Phillips2013}, $f(x) \coloneqq h \, d_K(P, x)$ with
$$
d_K(P, x)^2 \coloneqq \kappa(P, P) + K(x, x) - 2 \kappa(P, x) \enspace , \qquad \kappa(P, x) \coloneqq \frac{1}{n} \sum_{j=1}^n K(x_j, x) \enspace ,
$$
the empirical measure $P$ of the point cloud, and the Gaussian kernel $K(x, y) \coloneqq \exp(-\lVert x - y \rVert^2 / 2h^2)$. The prefactor $h$ ensures that $f$ is 1-Lipschitz, as for the DTM. We set $h$ to the median pairwise distance of the original point cloud, independently of the imputation outcomes. Both $h$ and the filtration truncation are shared across all reconstructions (Appendix~\ref{subsec:implementation}). Appendix~\ref{subsec:filtration_sweep} varies masses and bandwidths.

We measure the imputation error $d_{\IMP}$ using the standard reconstruction metrics \emph{Root-Mean-Square Error} (RMSE) and \emph{Mean Absolute Error} (MAE), computed between $X$ and $\widehat{X}$. Both are evaluated over all $n \times d$ entries, so $\RMSE \coloneqq \lVert X - \widehat{X} \rVert_F / \sqrt{nd}$ measures the overall perturbation of the cloud, like the topological distances, which compare entire diagrams. It equals $\sqrt{\MR}$ times the RMSE on the masked entries.

For the stability bound (Section~\ref{sec:ph}), we also record the largest displacement $e_\infty$. We measure $d_{\TOPO}$ between $D(X)$ and $D(\widehat{X})$ in \Hd{0}--\Hd{2} with \WS, \BN, \PL, and \PI, using the combinations in Table~\ref{tab:grid} (Appendix~\ref{subsec:grid}). Settings involving randomness (MCAR and MNAR masks, stochastic imputers, random references) are averaged over \vSeedN\ seeds. MAR masks are deterministic and shared by all imputers and references.

Since raw topological distances are hard to interpret on their own, we compare them against reference perturbations on the same masks. The \emph{shuffled ground truth} (\SGT) restores the removed values of each feature in a randomly permuted order, a random hot-deck imputation that preserves each feature's marginal distribution but destroys its dependencies on other features, providing a reference distance $d_{\SGT}$. \SGT\ requires the hidden values and is thus available only in a masking experiment such as ours.
 
A \emph{random subsample} (\RS) of 80\% of the original points provides a noise floor $d_{\RS}$. Because the subsample has fewer points, its distance on \Hd{0} is dominated by the removed features for \WS\ and \PI. The two references of equal cardinality below guard against this.  We also report results for 70\% and 90\% subsamples. The first, an \emph{RMSE-matched jitter}, adds Gaussian noise to the masked entries with a standard deviation equal to the masked-entry RMSE of the $k$NN imputation. The second, used for the manifolds, is a \emph{fresh sample} of the same size. Finally, \emph{complete-case analysis} (\CCA) provides a reference distance $d_{\CCA}$ for the effect of listwise deletion. The \emph{imputation-free} reference applies Vietoris--Rips directly to the masked data with the nan-Euclidean distance, \ie, the Euclidean distance on coordinates observed in both points, rescaled to all $d$ coordinates. Appendix~\ref{subsec:betti} checks Betti-number recovery on the manifolds.

All code, the experiment configuration, the pinned environment, the raw results, and all original and reconstructed persistence diagrams are archived on Zenodo~\citep{noehre2026archive}. A single configuration file specifies the full grid, all hyperparameters, and all seeds (Appendix~\ref{subsec:implementation}), following \citet{hille2024reproducibility}. The OpenML datasets are fetched by their IDs, and a script reproduces their selection. Unit tests cover masking, imputation, and the filtrations. Recomputing all diagrams takes about 18{,}000 CPU core-hours, but a single notebook reproduces every figure, table, and number from the archived results.

All tests are non-parametric and paired by dataset unless stated otherwise, with the dataset as the statistical unit. We use the Friedman test for multiple conditions, the Wilcoxon signed-rank test for paired comparisons, and the Mann--Whitney $U$ test for independent groups. $r_s$ is Spearman's rank correlation. $p$-values are Holm-corrected within each family (one table column or measure block, stated in each caption). Asterisks (*, **, ***) indicate corrected $p$-values below $.05$, $.01$, and $.001$, respectively. Since a non-significant test does not show that two quantities agree, we support such statements with a distribution-free 95\% confidence interval (CI) for the median across datasets. The interval is based on order statistics and has 96.5\% coverage for 15 datasets, without adjustment for multiple comparisons. To handle exact zeros when taking logarithms, we add 1\% of the median positive value within each (dataset, filtration, distance, dimension) group. Using 0.1\% or 10\% does not change the direction of any result (Appendix~\ref{subsec:eps}). To compare imputers (or filtrations), we rank them within each (dataset, measure, dimension, missing rate) cell and average these ranks within each dataset (\emph{consensus rank}). The error growth is measured by the elasticity $\beta$, the slope of the least-squares fit of $\log d$ against $\log \MR$. Since saturating curves are fitted poorly (Appendix~\ref{subsec:growth_fit}), we check the growth comparisons of RQ3 with the fit-free two-point elasticity $\log(d(40\%) / d(5\%)) / \log 8$. Differences $\Delta\beta_{\RMSE} \coloneqq \beta_{\TOPO} - \beta_{\RMSE}$ (or $\Delta\beta_{e_\infty}$) indicate whether the topological error grows more slowly ($\Delta\beta < 0$) or faster. Finally, the \emph{relative topological error} $\rho \coloneqq d_{\TOPO} / d_{\SGT}$ compares an imputation with a reference that preserves every marginal but destroys all dependence between features; thus, $\rho \approx 1$ means no better preservation than \SGT. We compute $\rho$ at each missing rate, aggregate it per dataset using the geometric mean across rates (and across distances or dimensions included in each reported value), and report the median across datasets. Since even Mean imputation reaches $\rho < 1$ on sum-type measures, we read $\rho$ together with the spread between imputers (Table~\ref{tab:imputation}).

\section{Results}
\label{sec:results}
The results address the six research questions: the missingness-only reference (RQ1), imputer performance (RQ2), imputation versus topological error (RQ3), the role of dataset properties (RQ4), the missingness mechanism (RQ5), and the filtration (RQ6).
\subsection{Reference Scale (RQ1)}
\label{subsec:res_reference}
We first measure how missingness alone distorts persistent features, establishing a reference for assessing imputation (Figure~\ref{fig:baseline}; see Table~\ref{tab:baseline} in Appendix~\ref{subsec:tables} for the values). We compare the shuffled ground truth (\SGT) and complete-case analysis (\CCA) with the noise floor $d_{\RS}$ from an 80\% random subsample. A ratio above one means that the perturbation distorts the topology more than removing a fifth of the points.
\begin{figure}[t]
    \centering
    \includegraphics[width=\linewidth]{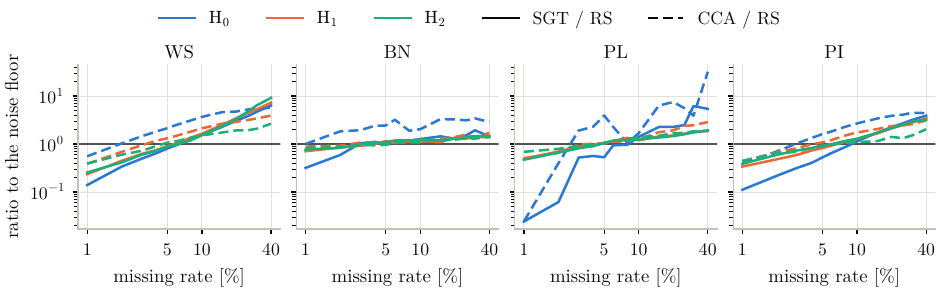}
    \caption{Shuffled ground truth (solid) and complete-case analysis (dashed) relative to the noise floor of an 80\% random subsample (VR, MAR, medians over 18 datasets).}
    \label{fig:baseline}
\end{figure}

\begin{finding}
    At low missing rates, filling the gaps with shuffled true values (\SGT) changes the topology no more than losing 20\% of the sample. $k$NN imputation changes it less than equally large unstructured noise.
\end{finding}

Topological distortion becomes measurable at the break-even rate $\MR^*$, the smallest missing rate at which $d_{\SGT}$ exceeds $d_{\RS}$, based on the average log-ratio across the 12 measures. Its median is \vMRstarSynMed\% for synthetic manifolds and \vMRstarRealMed\% for real-world data, with wide variation across datasets (\vMRstarSynMin--\vMRstarSynMax\% and \vMRstarRealMin--\vMRstarRealMax\%; Table~\ref{tab:mrstar}).

At 5\% missingness, the shuffled-to-subsample ratio ($d_{\SGT} / d_{\RS}$) remains below or close to 1.0 (\vSgtRsFiveMin--\vSgtRsFiveMax\ across the 12 measures). At 40\% missingness, the Wasserstein distance rises to \vSgtRsFortyWSMin--\vSgtRsFortyWSMax$\times$ the noise floor, while the bottleneck distance reaches only \vSgtRsFortyBNMin--\vSgtRsFortyBNMax$\times$. \CCA\ already exceeds the noise floor at 5\% for \vCcaRsFiveAboveOne\ of the 12 measures in the median, significantly for \vCcaRsFiveSig. With about half the features masked, \CCA\ keeps a median of only \vCcaKeepFive\% of rows at 5\% missingness, \vCcaKeepTen\% at 10\%, and \vCcaKeepTwentyFive\% at 25\% (MAR).

On the manifolds, a fresh sample of the same size yields a break-even rate similar to the 80\% subsample, supporting its use as a proxy for sampling noise (Appendix~\ref{subsec:more_figures}). $k$NN imputation also stays closer to the original diagram than RMSE-matched jitter, which keeps all points and has the same coordinate error. This holds across all \vKnnJitterN\ datasets (median ratio \vKnnJitterMed, Wilcoxon $p \vKnnJitterP$; \vKnnJitterMeasureMin--\vKnnJitterMeasureMax\ across measures). The shuffled ground truth also remains below the jitter in the median at every missing rate (\vSgtJitterMin--\vSgtJitterMax), although it exceeds the jitter at some rate on all but \vMRstarJitterNever\ of the \vMRstarJitterN\ datasets. This is consistent with imputed values being averages of observed values, which stay near the data. Finally, persistent homology without imputation, using nan-Euclidean distances, offers no advantage over $k$NN at low rates, though it matches the simple imputers. Its topological error is \vNoImpKnnOne$\times$ that of $k$NN at 1\%, falling to \vNoImpKnnForty$\times$ at 40\%, and is higher on \vNoImpWorseThanKnn\ of \vNoImpN\ datasets.

\subsection{Imputation (RQ2)}
\label{subsec:res_imputation}
\begin{figure}[t]
    \centering
    \includegraphics[width=\linewidth]{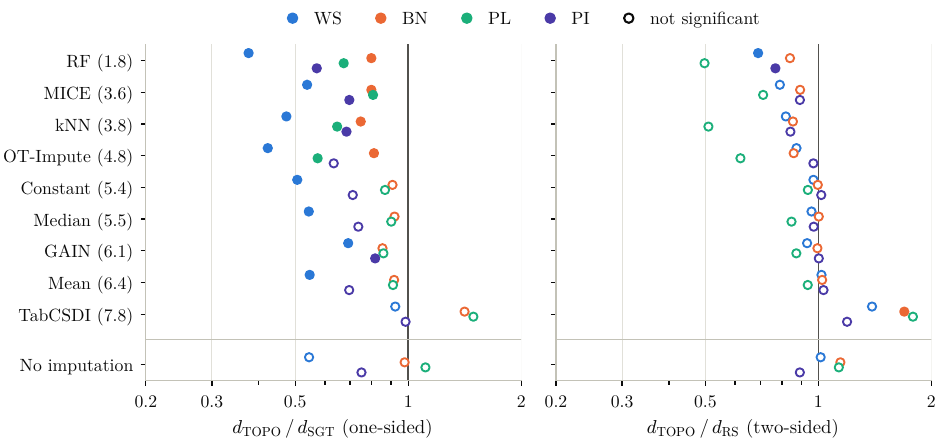}
    \caption{Imputation performance relative to $d_{\SGT}$ and $d_{\RS}$ (VR, MAR, 5/10/25\%, 18 datasets). Median distance ratio across datasets, averaged over dimensions and rates per dataset. Imputers ordered by mean consensus rank (in brackets), with the imputation-free reference below the line. Filled circles indicate significant Wilcoxon tests (one-sided vs.\ \SGT, two-sided vs.\ \RS, Holm, 40 tests per panel). Values in Table~\ref{tab:imputation}.}
    \label{fig:imputation}
\end{figure}

\begin{finding}
    Imputers differ significantly in how well they preserve topology. Random Forest ranks first and significantly outperforms the simple, deep, and transport-based imputers. MICE and $k$NN follow, with no significant differences from Random Forest or the simple imputers.
\end{finding}

The imputation methods differ significantly across all distance measures (Friedman $p \vImpFriedmanDistMaxP$; Figure~\ref{fig:imputation}). Random Forest (RF) ranks first (mean consensus rank \vImpRankRF), followed by MICE (\vImpRankMICE), $k$NN (\vImpRankkNN), and OT-Impute (\vImpRankOTImpute). After Holm correction, \vPairsSig\ of the 36 pairwise comparisons remain significant (Appendix~\ref{subsec:pairwise_imputers}). RF outperforms all three simple and all three deep or transport-based imputers, while neither MICE nor $k$NN significantly outperforms the simple imputers. Against the noise floor, only RF is significantly closer to the original diagram than the 80\% subsample (for \vImpRFRsSig\ of four distances), while TabCSDI is farther from it than the subsample. On the 15 real-world datasets, RF, MICE, and $k$NN keep their order (Table~\ref{tab:imputation}, ``Real''). The Constant imputer ranks with Mean and Median. RMSE and topological rankings agree closely in aggregate ($r_s = \vImpRmseRankSpearman$ between mean ranks) but only moderately within real-world datasets (median $r_s = \vImpRmseRankRealMed$ [\vImpRmseRankRealLo, \vImpRmseRankRealHi]). Mean and Median rank last by RMSE but mid-field topologically, and TabCSDI has higher RMSE than Mean on \vImpTabcsdiRmseWorseMean\ of \vImpRmseN\ datasets.

 A single imputed diagram is itself uncertain. Two MICE draws on the same mask differ by a median of \vSpreadBNMed\ (\BN) and \vSpreadWSMed\ (\WS) times as much as each differs from the original (four datasets; Appendix~\ref{subsec:mice_spread}).

\subsection{Growth (RQ3)}
\label{subsec:res_growth}
We impute each dataset with $k$NN at 13 missing rates from 1\% to 40\% under MAR and compare each topological distance with the raw imputation error on the same imputed datasets (Figures~\ref{fig:growth} and~\ref{fig:tradeoff}; Tables~\ref{tab:growth} and~\ref{tab:growth_ci} in Appendix~\ref{subsec:tables}) and with the largest displacement $e_\infty$ that controls the stability bound.

\begin{figure}[t]
    \centering
    \includegraphics[width=\linewidth]{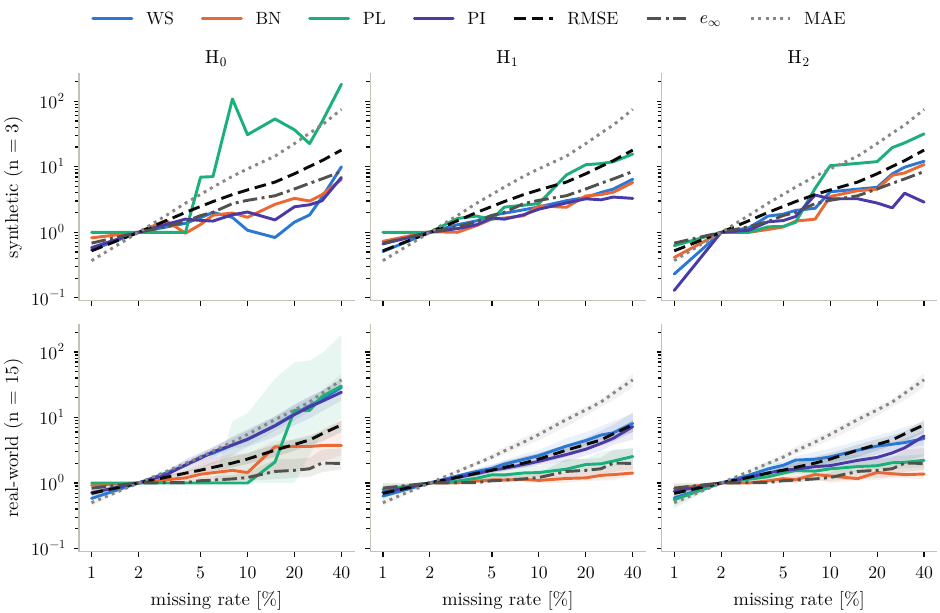}
    \caption{Topological error, raw imputation error, and largest displacement $e_\infty$ ($k$NN, VR, MAR, 1--40\%), normalized by their median at the three lowest rates. Medians and IQR over real-world datasets.}
    \label{fig:growth}
\end{figure}

\begin{finding}
  On real-world data and for $k$NN imputation under MAR, \BN\ and \PL\ on \Hd{1}--\Hd{2} grow more slowly than RMSE (Holm-significant for three of the four) and cannot be distinguished from the growth of $e_\infty$. \WS\ and \PI\ grow faster than $e_\infty$. On \Hd{1} their growth is consistent with RMSE, and on \Hd{0} with MAE.
\end{finding}
Across the 15 real-world datasets, \BN\ and \PL\ on \Hd{1}--\Hd{2} grow more slowly than RMSE ($\Delta\beta_{\RMSE}$ from $\vDRmseMaxMin$ to $\vDRmseMaxMax$, every unadjusted 95\% CI below zero) and are consistent with the growth of $e_\infty$ ($\Delta\beta_{e_\infty}$ from $\vCiMaxEinfMin$ to $\vCiMaxEinfMax$, every CI containing zero). Differences within $[\vCiMaxEinfLo, \vCiMaxEinfHi]$ therefore cannot be excluded.

For \WS\ and \PI\ on \Hd{1}, growth is consistent with RMSE (CIs for $\Delta\beta_{\RMSE}$ contain zero) but exceeds that of $e_\infty$ (CIs above zero). On \Hd{2}, growth lies between or matches the two references, depending on measure and estimate. On \Hd{0}, \WS\ and \PI\ grow faster than both references, with $\Delta\beta_{\RMSE}$ reaching $\vDRmseWSHzero$ for \WS. Saturating curves (mostly \BN\ and \PL) are fitted poorly by a constant elasticity ($R^2 < 0.8$ for \vFitsLowRTwo\ of \vFitsN\ curves, and for $e_\infty$ on \vFitsLowEinf\ of \vFitsEinfN\ datasets; Table~\ref{tab:growth_fit}). The fit-free two-point elasticity agrees for all measures except \WS\ and \PI\ on \Hd{2}, where it indicates slower growth than RMSE (Table~\ref{tab:growth_ci}). This reflects their stability: max-type measures depend on the largest perturbation, whereas sum-type measures accumulate error across perturbed points, particularly in \Hd{0}, where every point contributes a feature. The bound $d_B \leq 2 e_\infty / \operatorname{diam}(X)$ holds in all \vTauN\ settings but is too loose to explain max-type growth (median ratio \vTauMed; Appendix~\ref{subsec:tightness}). Rather, the cap from Section~\ref{sec:ph} applies: \BN\ and \PL\ cannot exceed half the largest persistence in either diagram and saturate there. Among raw references, $\beta = \vBetaMaeReal$ (MAE), \vBetaRmseReal\ (RMSE), and \vBetaEinfReal\ ($e_\infty$).

\begin{figure}[t]
    \centering
    \includegraphics[width=\linewidth]{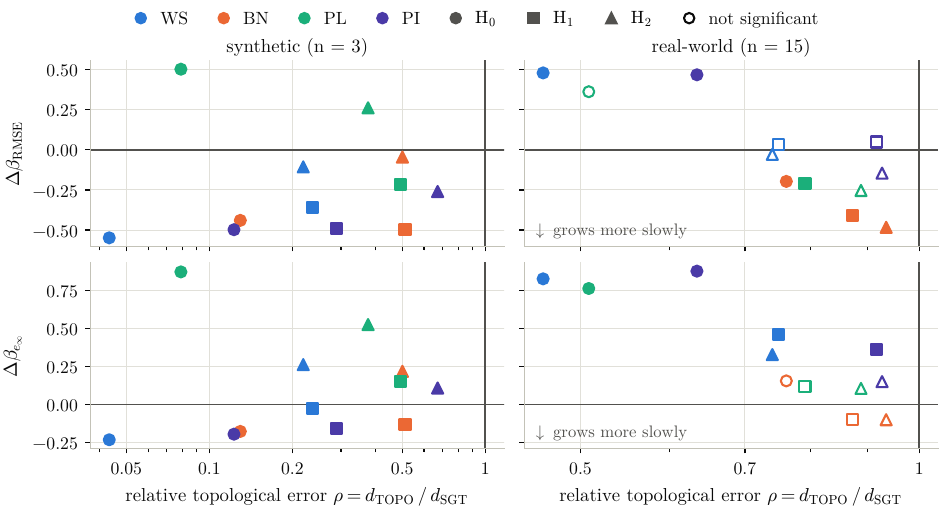}
    \caption{Stability against sensitivity ($k$NN, VR, MAR, 1--40\%). Median elasticity difference relative to RMSE (top) and $e_\infty$ (bottom) against the median relative topological error $\rho = d_{\TOPO} / d_{\SGT}$. Real-world data: hollow markers indicate non-significant Wilcoxon tests (Holm correction across 12 measures per panel). Synthetic data: medians over three datasets, not tested.}
    \label{fig:tradeoff}
\end{figure}

\begin{finding}
  On real-world data and for $k$NN imputation, slower growth co-occurs with a smaller advantage over the shuffled reference, mainly due to the contrast between \Hd{0} and \Hd{1}--\Hd{2}.
\end{finding}

For \BN\ and \PL\ on \Hd{1}--\Hd{2}, $\rho = \vRhoMaxMin\text{--}\vRhoMaxMax$, so $k$NN imputation stays nearly as far from the ground truth as \SGT. The spread between imputers agrees: from RF to Mean, the ratio to \SGT\ rises from \vImpSgtRatioWSRF\ to \vImpSgtRatioWSMean\ on \WS\ but only from \vImpSgtRatioBNRF\ to \vImpSgtRatioBNMean\ on \BN\ (Table~\ref{tab:imputation}). The saturation at higher rates therefore reflects information loss rather than robustness, possibly because these diagrams contain mostly short-lived features. In contrast, \WS, \PL, and \PI\ on \Hd{0} remain more sensitive ($\rho = \vRhoWSHzero$, $\vRhoPLHzero$, and $\vRhoPIHzero$), but grow faster than RMSE. Within each dataset, $\Delta\beta_{\RMSE}$ and $\rho$ are negatively correlated across the 12 measures (median $r_s = \vTradeoffDsMed$ [95\% CI \vTradeoffDsLo, \vTradeoffDsHi]). The correlation is negative in \vTradeoffDsNeg\ of \vTradeoffDsN\ datasets (one-sided Wilcoxon $p \vTradeoffDsP$; Figure~\ref{fig:tradeoff}).

\begin{finding}
    On the manifolds, most measures grow more slowly than RMSE without losing sensitivity.
\end{finding}

On at least two of the three manifolds, \vSynSlowerRmse{} of 12 measures grow more slowly than RMSE, including \WS\ and \PI, and all keep $\rho \leq \vSynRhoMax$ (descriptive). Unlike on real-world data, even \BN\ and \PL\ on \Hd{1}--\Hd{2} stay well below \SGT. But RMSE grows faster than on real-world data ($\beta = \vBetaRmseSyn$ vs.\ \vBetaRmseReal), making slower growth easier.

\subsection{Dataset Properties (RQ4)}
\label{subsec:res_properties}
\begin{figure}[t]
    \centering
    \includegraphics[width=\linewidth]{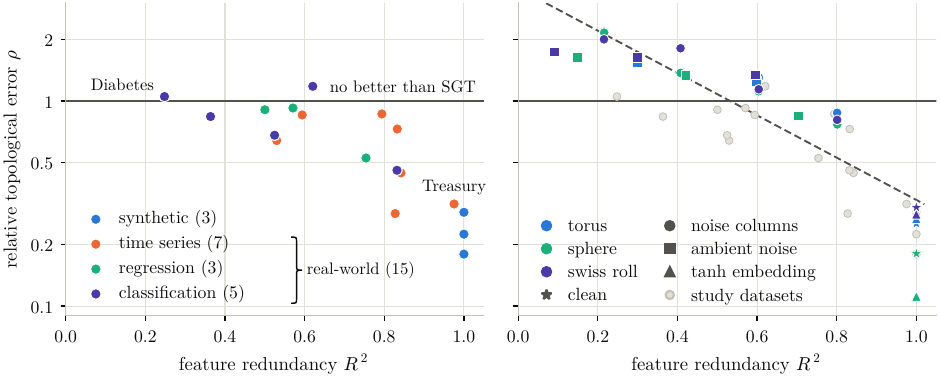}
    \caption{Feature redundancy (mean leave-one-out $R^2$) vs.\ relative topological error $\rho$ ($k$NN, VR, MAR, log scale). Left: 18 study datasets. Right: 27 sweep variants (noise columns, ambient noise, tanh embedding), the fit $\log \rho \sim R^2 + \text{manifold}$ (dashed), and study datasets (gray).}
    \label{fig:redundancy}
\end{figure}

\begin{finding}
    Topology is better preserved when missing values can be predicted from the observed features.
\end{finding}

The three synthetic manifolds have a lower relative topological error than \vRhoRealAboveSynMax\ of the 15 real-world datasets ($\rho = \vRhoSynMin$--$\vRhoSynMax$ vs.\ median \vRhoRealMed; Mann--Whitney $p \vRhoMannWhitneyP$). This may reflect their high feature redundancy: every feature is linearly predictable from the others ($R^2 = 1$). Across real-world datasets, too, greater redundancy correlates with lower relative topological error ($r_s = \vRedSpearman$, $p \vRedSpearmanP$). The three best-preserved real-world datasets are redundant time series (Table~\ref{tab:rq4}), but within the \vRqfourTSN\ time series and the \vRqfourOtherN\ other datasets, the correlation is not significant ($r_s = \vRqfourTSSpearman$ and \vRqfourOtherSpearman, respectively). The association persists after controlling for RMSE (partial $r_s = \vRqfourPartial$, $p \vRqfourPartialP$). Appendix~\ref{subsec:rq4} adds nonlinear redundancy and intrinsic dimension.

The synthetic sweep tests this relationship (Figure~\ref{fig:redundancy}, right). Replacing linear mixtures of the intrinsic coordinates with pure-noise columns or adding ambient noise reduces feature redundancy (Appendix~\ref{subsec:data}). The relative topological error increases as redundancy decreases ($r_s = \vSweepSpearman$ across the \vSweepN\ variants, $p \vSweepSpearmanP$). A regression of $\log \rho$ on $R^2$, with manifold as a factor, shows that a decrease of 0.5 in $R^2$ multiplies $\rho$ by about \vSweepSlopeFactor\ ($p \vSweepSlopeP$). Every variant with $R^2 \leq 0.6$ performs worse than shuffling ($\rho > 1$; \vSweepAboveOne\ of \vSweepN\ variants overall).  Most study datasets lie at or below the sweep fit. This is expected for $k$NN, which imputes a feature that the others do not predict with values near its mean, contracting the point cloud, whereas \SGT\ draws values from the feature's marginal distribution, preserving its spread, exactly so for pure noise.

\subsection{Missingness Mechanism (RQ5)}
\label{subsec:res_mechanism}
\begin{finding}
    For our masks, topological error does not follow raw imputation error across mechanisms: RMSE peaks under MNAR, but topological error is lowest under MAR and not significantly higher under MNAR.
\end{finding}

Relative to MCAR, the RMSE of the same $k$NN imputations is \vMechRmseMarRatio$\times$ higher under MAR and \vMechRmseMnarRatio$\times$ higher under MNAR (real-world median; Figure~\ref{fig:mechanism} in Appendix~\ref{subsec:more_figures}, Table~\ref{tab:mechanism} in Appendix~\ref{subsec:tables}). The topological error (geometric mean over rates and measures) differs. Under MAR, it is \vMechKnnMarRatio$\times$ that under MCAR (95\% CI \vMechKnnMarLo--\vMechKnnMarHi), lower on \vMechKnnMarLower\ of 15 datasets ($p \vMechKnnMarP$). Under MNAR, it is \vMechKnnMnarRatio$\times$ that under MCAR (95\% CI \vMechKnnMnarLo--\vMechKnnMnarHi, $p \vMechKnnMnarP$). \SGT, in contrast, has lower errors under MNAR for \vMechSgtLowerMin--15 of 15 datasets (largest Holm $p \vMechSgtMaxP$). Shuffling gaps of similar extreme values yields little displacement. Thus, MNAR produces more biased imputations but a weaker shuffled ground truth, so its higher relative topological error (median $\rho = \vMechRhoRealMnar$ vs.\ \vMechRhoRealMcar\ under MCAR) reflects the reference rather than worse topological reconstruction.

\subsection{Filtration (RQ6)}
\label{subsec:res_filtration}
\begin{figure}[t]
    \centering
    \includegraphics[width=0.75\linewidth]{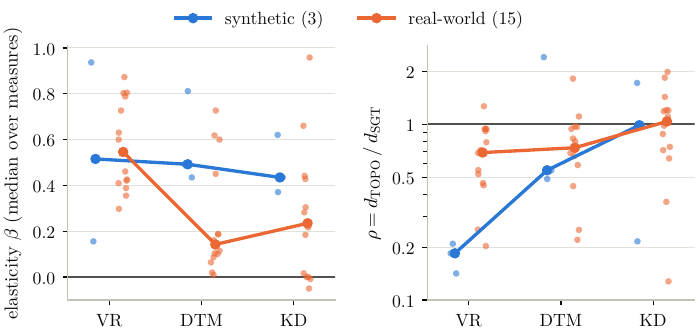}
    \caption{Stability and sensitivity of the filtrations ($k$NN, MAR, 5--25\%), measured by the per-dataset elasticity $\beta$ over the three rates (median across measures, lower is more stable) and the relative topological error $\rho = d_{\TOPO} / d_{\SGT}$ for the same filtration (lower is more sensitive). Lines connect the medians. Cells where any filtration has no features are omitted. Values per measure in Table~\ref{tab:filtration}.}
    \label{fig:filtration}
\end{figure}

\begin{finding}
    On real-world data, DTM and KD grow significantly more slowly than VR. KD is less sensitive to imputation quality in all analysis variants (significantly in the main one). For DTM, a loss of sensitivity is possible but not significant. On the manifolds, neither is clearly more stable, and both are less sensitive.
\end{finding}

KD diagrams are often empty in \Hd{2} (\vFiltEmptyKdHtwoReal\ of 15 real-world datasets), giving $\beta = 0$ and an undefined $\rho$, so we omit the \vFiltEmptyCells\ of \vFiltCellsN\ (dataset, measure, dimension) cells where any filtration has no features. Since this rule was set post hoc, Appendix~\ref{subsec:filtration_sweep} uses all cells.

On real-world data, DTM and KD grow significantly more slowly than VR ($\Delta\beta = \vFiltDtmBetaDiff$ [95\% CI $\vFiltDtmBetaDiffLo$, $\vFiltDtmBetaDiffHi$] and $\vFiltKdBetaDiff$ [$\vFiltKdBetaDiffLo$, $\vFiltKdBetaDiffHi$]; Friedman $p \vFiltFriedmanRealP$; Figure~\ref{fig:filtration}). The relative topological error of DTM is not significantly higher than for VR ($\rho = \vFiltDtmRhoReal$ vs.\ \vFiltVrRhoReal; ratio \vFiltDtmRhoRatio\ [\vFiltDtmRhoRatioLo, \vFiltDtmRhoRatioHi], $p \vFiltRhoDtmVsVrP$). Yet the confidence interval allows a substantial loss of sensitivity, and \vFiltRhoAboveOneDtm\ of 12 measures have a median $\rho > 1$ with DTM, vs.\ \vFiltRhoAboveOneVr\ with VR. KD performs no better than \SGT\ ($\rho = \vFiltKdRhoReal$; ratio to VR \vFiltKdRhoRatio\ [\vFiltKdRhoRatioLo, \vFiltKdRhoRatioHi], Holm $p \vFiltRhoKdVsVrP$), reproducing the stability--sensitivity trade-off of RQ3. The ratio is similar for all cells and other offsets $\varepsilon$ (\vSensKdRhoMin--\vSensKdRhoMax), though not significant in the all-cells analysis or at $\varepsilon = 0.1\%$ (Appendices~\ref{subsec:filtration_sweep} and~\ref{subsec:eps}). On the manifolds, VR, DTM, and KD grow at similar rates (median $\beta = \vFiltVrBetaSyn$, \vFiltDtmBetaSyn, and \vFiltKdBetaSyn), but smoothing reduces sensitivity ($\rho = \vFiltVrRhoSyn$, \vFiltDtmRhoSyn, and \vFiltKdRhoSyn). With Silverman's rule~\citep{Silverman1986}, KD grows about as fast as VR (Appendix~\ref{subsec:filtration_sweep}), so smoothing, not the filtration family, slows growth.

\section{Discussion}
\label{sec:discussion}
\paragraph{Stability comes at the cost of sensitivity.}
For real-world data, the summaries that grow most slowly with missingness are also the least sensitive to structural loss, mainly in \Hd{1}--\Hd{2}. \BN\ and \PL\ on \Hd{1}--\Hd{2} increase more slowly than RMSE but barely outperform the shuffled ground truth (Figures~\ref{fig:growth} and~\ref{fig:tradeoff}). Their robustness therefore reflects limited sensitivity rather than better preservation. The stability bounds do not explain this behavior, but max-type measures likely saturate at half the largest persistence (Section~\ref{subsec:res_growth}), whereas sum-type measures grow like the $L^1$ and $L^2$ norms of the perturbation. The kernel-distance filtration shows a similar trade-off (Figure~\ref{fig:filtration}). Robustness claims must therefore consider the measure, homological dimension, and filtration, and report stability alongside sensitivity.

\paragraph{Feature redundancy $\leftrightarrow$ topological preservation.}
The trade-off is weaker when missing values can be recovered from the observed features. This holds for the manifolds and the synthetic sweep, where imputation becomes worse than shuffling once $R^2 \leq 0.6$ (Figure~\ref{fig:redundancy}). The three best-preserved real-world datasets are redundant time series, whose trends predict missing values.

\paragraph{Raw imputation error $\neq$ topological error.}
The raw imputation error increases from MCAR to MAR to MNAR, but the topological error does not, and $k$NN imputation changes topology less than isotropic noise of equal RMSE. Raw imputation error alone thus does not indicate whether topology is preserved, although on the same mask, the RMSE ranking of imputers roughly follows the topological one. Nor do the two topological criteria agree: the diagram distance is lowest under MAR, whereas the Betti numbers of the torus are recovered most often under MCAR (Appendix~\ref{subsec:betti}). A possible but untested explanation is that MAR and MNAR masks concentrate gaps in rows with low values, so the perturbation is local: most of the diagram is unchanged, while a local break can still destroy a loop or void.

\paragraph{Practical implications.}
Below the break-even rate (median \vMRstarRealMed\% on real-world data), shuffling stays within the sampling noise of an 80\% subsample, so imputers that beat shuffling can be expected to as well. Only Random Forest preserves topology significantly better than simple imputers. Since slow error growth may reflect limited sensitivity, evaluations should compare multiple imputers and multiple draws of stochastic ones. Weighted filtrations such as DTM grow more slowly but should be checked against a shuffled reference.

\section{Limitations}
\label{sec:limitations}
We consider three synthetic manifolds and 15 real-world datasets from OpenML, each with at most 5000 points and 20 features. Larger or higher-dimensional datasets may behave differently. With only 15 real-world datasets, the tests have limited power to detect small effects. Non-significant differences, such as those between Random Forest, $k$NN, and MICE or between the relative topological errors of DTM and VR, are inconclusive rather than evidence of equivalence. The redundancy effect is supported by the synthetic sweep, but only for manifolds whose redundancy is varied through noise columns and ambient noise. On real-world data, the relationship is observational and may partly reflect differences in dataset type, as the most redundant datasets are mostly time series. Time series are treated as point clouds, ignoring temporal order.

Missing values are generated artificially~\citep{Mangussi2025, Santos2019} by masking complete datasets and therefore cannot reflect all patterns present in real-world data, such as entire features, records, or time windows being missing. All imputers use fixed, untuned hyperparameters (Appendix~\ref{subsec:implementation}). Deep models also tend to be weaker on small and medium-sized tabular datasets~\citep{Grinsztajn2022, Jager2021, Jarrett2022}, so GAIN and TabCSDI are not shown at their best. The MAR mask, as implemented in mdatagen~\citep{Mangussi2025}, is deterministic, with one mask per missing rate, so the results do not capture variation between masks and may differ under other MAR designs. MNAR similarly masks the lowest values of each selected feature deterministically. In all mechanisms, only about half of the features are masked, so every row keeps complete predictors, and at high rates the MAR and MNAR masks remove one tail of a feature, so that imputers must extrapolate. For feasibility, RQ3--RQ6 and the RMSE-matched jitter use only $k$NN imputation, and other imputers may interact differently with mechanisms and filtrations.

The topological error is measured against the complete sample, so on real-world data, it measures changes in the diagram rather than the recovery of an underlying structure, if one exists. Under MNAR, the shuffled reference is a weaker baseline, making relative topological errors hard to compare across mechanisms. The weighted filtrations depend on a smoothing parameter, fixed a priori, whose choice can affect their stability (Appendix~\ref{subsec:filtration_sweep}). \PL\ uses only the first landscape and \PI\ uniform weights.

\section{Conclusion}
\label{sec:conclusion}
We systematically investigated how imputation affects persistent homology across imputers, missingness mechanisms and rates, filtrations, and distance measures, relative to reference perturbations of known type and size. On real-world data, max-type measures in \Hd{1}--\Hd{2} grow more slowly but are less sensitive to imputation quality, a trade-off that is weaker in highly redundant datasets such as the synthetic manifolds. This highlights the need to assess stability and sensitivity together when evaluating topological robustness to missing data, ideally with a shuffled reference and multiple imputation methods. Future work should cover larger, higher-dimensional, and mixed-type datasets, other missingness patterns, and data-dependent reconstruction methods.
 
\backmatter

\section*{Declarations}

\bmhead{Funding}
No funding was received for conducting this study.

\bmhead{Competing interests}
The authors declare no competing interests.

\bmhead{Data availability}
The OpenML datasets are public and fetched by ID. All original and reconstructed persistence diagrams and raw results are archived on Zenodo~\citep{noehre2026archive}.

\bmhead{Code availability}
Code, configuration, and pinned environment are on Zenodo~\citep{noehre2026archive}.

\bmhead{Author contributions}
M.N. conceived the study, implemented the experiments, analyzed the results, and wrote the manuscript. T.H. contributed to the conceptualization and methodology, supervised the work, and revised the manuscript. All authors read and approved the final manuscript.

\begin{appendices}
\section{Additional Details and Results}
\label{sec:appendix}
\subsection{Datasets and Imputation Methods}
\label{subsec:data}
Table~\ref{tab:datasets} lists the datasets and Table~\ref{tab:imputers} summarizes the imputation methods. Each manifold sample $S \in \R^{1000 \times 3}$ is padded with zeros to 20 dimensions and transformed using a seeded random orthogonal matrix. Specifically, $X \coloneqq S Q^\top$, where $Q \in \R^{20 \times 3}$ has orthonormal columns. Thus, all 20 features are linear combinations of the three intrinsic coordinates (rank 3), and $z$-score normalization follows this step.

The controlled sweep in RQ4 varies this construction for each manifold, yielding 27 seeded variants. Three aspects are varied. \emph{Noise columns:} only $20 - c$ columns are linear combinations of the intrinsic coordinates, while $c \in \{0, 4, 8, 12, 16\}$ columns contain independent $\mathcal{N}(0, 1)$ noise. The case $c = 0$ corresponds to the original study manifold. \emph{Ambient noise:} Gaussian noise with standard deviation $\sigma \in \{0.05, 0.1, 0.2\}$ times the diameter of the original 3-dimensional sample is added to all 20 columns. \emph{Nonlinear embedding:} instead of the orthogonal map, the standardized sample is transformed by a random network with one $\tanh$ hidden layer of width 20 and a linear output layer. All variants are $z$-score normalized and analyzed like the study datasets ($k$NN imputation, VR, MAR, 13 rates, with shuffled and subsampled references).

\begin{table}[h]
    \centering
    \caption{Datasets, including the OpenML ID, size (features $\times$ samples), and dataset type.}
    \label{tab:datasets}
    \begin{tabular}{llll}
        \toprule
        Dataset & OpenML ID & Size & Type \\
        \midrule
        \textit{Sphere} & $-$ & $20 \times 1000$ & Synthetic Manifold\\
        \textit{Swiss Roll} & $-$ & $20 \times 1000$ & Synthetic Manifold\\
        \textit{Torus} & $-$ & $20 \times 1000$ & Synthetic Manifold\\
        \textit{Boston Weather Data} & 43623 & $20 \times 3749$ & Time Series\\
        \textit{Hungarian Chickenpox} & 42999 & $20 \times 522$ & Time Series\\
        \textit{Indian Stock Market} & 43402 & $8 \times 3509$ & Time Series\\
        \textit{RMFTSA LA Data} & 666 & $10 \times 508$ & Time Series\\
        \textit{Stock} & 223 & $9 \times 950$ & Time Series\\
        \textit{Treasury} & 42367 & $15 \times 1049$ & Time Series\\
        \textit{Weather Izmir} & 42369 & $9 \times 1461$ & Time Series\\
        \textit{Concrete Data} & 4353 & $9 \times 1030$ & Regression\\
        \textit{Red Wine Quality} & 43695 & $11 \times 1599$ & Regression\\
        \textit{White Wine Quality} & 44971 & $11 \times 4898$ & Regression\\
        \textit{Air Quality and Pollution} & 46762 & $9 \times 5000$ & Classification\\
        \textit{Debutanizer} & 23516 & $7 \times 2394$ & Classification\\
        \textit{Diabetes} & 43384 & $8 \times 768$ & Classification\\
        \textit{Football Player Position} & 46764 & $11 \times 3611$ & Classification\\
        \textit{Gender Recognition by Voice} & 43437 & $20 \times 3168$ & Classification\\
        \bottomrule
    \end{tabular}
\end{table} \begin{table}[h]
    \centering
    \caption{Imputation methods by family, each mapping a masked cloud $\widetilde{X}$ to a reconstructed cloud $\widehat{X}$.}
    \label{tab:imputers}
    \begin{tabular}{ll}
        \toprule
        Method & Description \\
        \midrule
        Constant & Complete-data column mean \\
        Mean & Column mean of observed entries \\
        Median & Column median of observed entries \\
        \midrule
        $k$NN & Averages the $k$ nearest observed rows~\citep{Batista2003} \\
        Random Forest & Iterative per-feature forest regression~\citep{Stekhoven2011} \\
        MICE & Chained equations, one draw per seed~\citep{VanBuuren2011} \\
        \midrule
        GAIN & Adversarial completion network~\citep{Yoon2018} \\
        TabCSDI & Conditional diffusion for tabular data~\citep{Zheng2022} \\
        OT-Impute & Batch-wise optimal-transport matching~\citep{Muzellec2020} \\
        \bottomrule
    \end{tabular}
\end{table} 
\subsection{Implementation Details}
\label{subsec:implementation}
All values below are set in the configuration of the code release~\citep{noehre2026archive}. We use Python 3.12 with GUDHI 3.13.0, giotto-tda 0.6.2 (giotto-ph 0.2.4), persim 0.3.8, scikit-learn 1.3.2, statsmodels 0.14.6, mdatagen 0.2.0, PyTorch 2.13.0, NumPy 1.26.4, SciPy 1.17.1, pandas 3.0.5, and tadasets 0.2.2.

\paragraph{Datasets.}
We select OpenML datasets that are active, contain no missing values or symbolic features, and have 8--50 numeric features and 500--5000 instances. For each dataset name, we retain only the latest version and include only datasets that can be loaded, yielding 148 candidates. We then manually exclude datasets with non-numeric or categorical features, duplicates, and synthetic data without meaningful topological structure (the Friedman and MA-BBOB benchmarks), leaving 15 datasets. The selection script and dataset ID lists are included in the code release. Target, label, and date columns are removed. \emph{Air Quality and Pollution} contains exactly 5000 instances, matching the upper limit of the selection criteria. All datasets are $z$-scored per feature using the complete data, which establishes the scale for measuring all errors. Before imputation, each masked dataset is standardized again using the mean and standard deviation of its observed entries, and the imputed values are transformed back. Thus, no imputer other than Constant uses statistics derived from the hidden values.

\paragraph{Masking.}
MCAR and MNAR mask $\lfloor d/2 \rfloor$ features, while MAR, as implemented in mdatagen, masks $\lceil d/2 \rceil$, so that exactly $\MR \cdot n d$ entries are missing in each case~\citep{Mangussi2025}. Consequently, each masked feature loses $2\,\MR$ of its values when $d$ is even, and between \vMaskColFortyMin\ and \vMaskColFortyMax\% at 40\% missingness, a range reached only under MAR. Under MCAR, features are selected at random and their entries are masked uniformly at random. Under MAR, features are paired by correlation, and one feature in each pair is masked in the rows where its partner has the lowest values. Under MNAR, features are selected at random and each is masked at its own lowest values. The corresponding mdatagen implementations are \texttt{mMCAR(\dots).random()} on the selected features, with the rate scaled by $d / \lfloor d/2 \rfloor$, \texttt{mMAR(n\_xmiss}$=\lfloor d/2 \rfloor$\texttt{).correlated(}$\MR$\texttt{)}, and \texttt{mMNAR(n\_xmiss}$=\lfloor d/2 \rfloor$\texttt{).random(}$\MR$\texttt{, deterministic=True)}. The MCAR and MNAR masks are regenerated for each seed, whereas the MAR mask is deterministic. The lower topological error under MAR (RQ5) is not explained by the extra masked feature. On the \vMechKnnMarEvenN\ real-world datasets with even $d$, where all mechanisms mask the same number of features, MAR yields lower error than MCAR on \vMechKnnMarEvenLower\ datasets (median ratio \vMechKnnMarEvenRatio).

\paragraph{Seeds.}
All repeated settings use seeds $1, \dots, \vSeedN$, while the within-imputation spread of MICE is evaluated with seeds $1, \dots, 10$, sharing the first \vSeedN\ draws with the main experiment. Each seed $s$ determines the MCAR features and entries, the MNAR features, the random states of Random Forest, MICE, GAIN, TabCSDI, and OT-Impute, as well as the random subsample, shuffled ground truth, matched jitter, and fresh manifold sample. Fully deterministic settings, namely the MAR mask combined with a deterministic imputer or with complete-case analysis, are run only once. Synthetic manifolds use seed 42 for both sampling and the orthogonal map, with fresh samples generated using the sample seed $(42, s)$. The 500-point subsample used for the cutoff is also generated with seed 42. Per-seed distances are archived alongside the aggregated results. Since datasets, rather than seeds, are the statistical units in all tests, repeated runs serve only to reduce the noise in each dataset's estimate. The median standard error of a \vSeedN-seed mean is \vSeedSEMin--\vSeedSEMax\% of the mean, depending on the distance, compared with a factor of \vBetweenFactorMin--\vBetweenFactorMax\ between datasets (one standard deviation of the log distance).

\paragraph{Compute.}
Computing all results once required approximately 18{,}000 CPU core-hours, measured over all tasks that took longer than one minute, each run in a single-threaded process. Persistent homology accounted for 94\% of the total. The computations ran on two servers, each equipped with two Intel Xeon Gold 5122 processors, one server with an Intel Xeon Silver 4309Y and an NVIDIA GeForce RTX 3090 (used by the deep imputers when available), and two nodes equipped with an Intel Xeon Phi 7250F.

\paragraph{Persistent homology.}
Diagrams are computed with giotto-tda~\citep{Tauzin2020}, using Ripser with edge collapse, on all points without subsampling, for \Hd{0}--\Hd{2}. Each filtration is truncated at 2.5 times the longest edge of the Euclidean minimum spanning tree of a random 500-point subsample of the original cloud. For DTM and KD, this cutoff is raised to the largest vertex value. Both the cutoff and the KD bandwidth are shared across all clouds from the same dataset. Features still alive at the cutoff are assigned the cutoff as their death, and the infinite \Hd{0} feature is removed. Births and deaths are normalized by the diameter of the original cloud. DTM and KD are weighted Rips filtrations with $p = 2$~\citep{Anai2018}. The DTM is $f(x) \coloneqq (\sum_{j=1}^{k} \lVert x - x_{(j)} \rVert^2 / (k + 1))^{1/2}$, where $x_{(j)}$ are the $k = \lceil m\, n \rceil$ nearest neighbors of $x$. KD uses $f(x) = h\, d_K(P, x)$ (Section~\ref{sec:setup}). Both filtrations use the same weighted Rips construction and differ only in the vertex function $f$.

\paragraph{Distances.}
\WS\ is $d_{W_1}$ with the Euclidean ground metric (persim), and \BN\ the bottleneck distance with $\lVert \cdot \rVert_\infty$ (GUDHI). Persistence landscapes use the first landscape sampled at 100 points, while persistence images are computed on a $100 \times 100$ grid over birth and persistence, with uniform weights and a Gaussian width of two pixels along the persistence axis. This makes the width scale with each diagram. For each dataset, filtration, and dimension, the landscape and image grids are fitted once to the original diagram and then shared across all diagrams compared with it. Image points falling outside the grid are projected onto its border. \PL\ is the $L^2$ distance between landscapes, computed as a Riemann sum over the grid, and \PI\ the Euclidean distance between persistence images.

\paragraph{Imputation-free reference.}
The nan-Euclidean distance between two points is the Euclidean distance over their shared observed coordinates, scaled by the square root of $d$ divided by the number of shared coordinates. Pairs with no shared coordinates are assigned infinite distance. Although the nan-Euclidean distance is not a metric, as the triangle inequality can fail, the Vietoris--Rips construction does not require the triangle inequality.

\paragraph{Imputers.}
$k$NN imputes missing values by averaging the $k = \min(\lfloor \sqrt{n} \rfloor, \lfloor n/2 \rfloor)$ nearest rows (scikit-learn). Random Forest uses scikit-learn's iterative imputer with 10 rounds and forests of 30 trees with a maximum depth of 15~\citep{Morvan2025}. MICE performs 5 iterations of chained equations (statsmodels) and uses a single imputed draw. GAIN uses three-layer networks, a batch size of 128, a hint rate of 0.9, $\alpha = 100$, and Adam with a learning rate of $10^{-3}$. It runs for $\operatorname{clip}(300 \lfloor n / 128 \rfloor, 2000, 10000)$ iterations on min-max scaled data. TabCSDI uses a transformer denoiser with 3 layers, 4 heads, and width 64. It runs 20 diffusion steps with a quadratic schedule from $10^{-4}$ to $0.5$, using Adam with a learning rate of $10^{-3}$ and a batch size of 128. Training lasts approximately 2000 gradient steps (at least 20 epochs), with early stopping after 20 epochs without improvement, and produces one sample. OT-Impute minimizes the Sinkhorn divergence between batches of 128 rows using RMSprop (learning rate $10^{-2}$), with 20 Sinkhorn iterations and $\varepsilon = 0.05$ times the median squared distance among 256 rows. It runs for $\max(200, \min(500, 50 \lfloor n / 128 \rfloor))$ iterations, with early stopping.

\clearpage
\subsection{Experimental Grid}
\label{subsec:grid}
Table~\ref{tab:grid} lists the levels of each experimental factor and the research questions whose experiments use them.

\begin{table}[h]
    \centering
    \caption{Experimental grid, generated from the experiment configuration.}
    \label{tab:grid}
    \small
    \begin{tabular}{l p{0.56\linewidth} l}
        \toprule
        Factor & Levels & Used in \\
        \midrule
        Datasets & 18 study datasets (Table~\ref{tab:datasets}) & RQ1--RQ6 \\
         & 3 synthetic manifolds & RQ2, RQ5 \\
         & 4 study datasets (Torus, Concrete Data, Treasury, Diabetes) & RQ2 \\
         & 27 synthetic variants (redundancy, ambient noise, nonlinear embedding) & RQ4 \\
        Mechanisms & MAR & RQ1--RQ6 \\
         & MCAR, MNAR & RQ1--RQ5 \\
        Missing rates & 5, 10, 25\% & RQ1--RQ6 \\
         & 13 rates, 1--40\% (MAR) & RQ1--RQ5 \\
        Imputers & $k$NN & RQ2--RQ6 \\
         & no imputation (nan-Euclidean VR) & RQ2--RQ3, RQ5 \\
         & Constant, Mean, Median, RF, MICE, GAIN, TabCSDI, OT-Impute & RQ2, RQ5 \\
        Filtrations & VR & RQ1--RQ6 \\
         & DTM ($m = 0.05$), DTM ($m = 0.01$), DTM ($m = 0.1$), DTM ($m = 0.2$), KD ($h = 1 \times$ median), KD ($h = 0.25 \times$ median), KD ($h = 0.5 \times$ median), KD ($h = 2 \times$ median), KD ($h$ = Silverman) & RQ6 \\
        Measures & \WS, \BN, \PL, \PI & RQ1--RQ6 \\
         & RMSE, MAE, $e_\infty$ & RQ2--RQ3, RQ5 \\
         & Betti numbers & RQ2, RQ5 \\
        References & \RS\ (80\%), \SGT & RQ1, RQ3--RQ6 \\
         & \CCA & RQ1, RQ3--RQ5 \\
         & \RS\ (70\%), \RS\ (90\%), matched jitter, fresh sample & RQ1 \\
        Dimensions & \Hd{0}, \Hd{1}, \Hd{2} & RQ1--RQ6 \\
        Seeds & 5 for every setting with a stochastic component (MCAR and MNAR masks, stochastic imputers, references); 10 MICE draws for the within-imputation spread & RQ1--RQ6 \\
        \bottomrule
    \end{tabular}
\end{table} 
\clearpage
\subsection{Pairwise Comparison of Imputation Methods}
\label{subsec:pairwise_imputers}
\begin{figure}[h]
    \centering
    \includegraphics[width=0.6\linewidth]{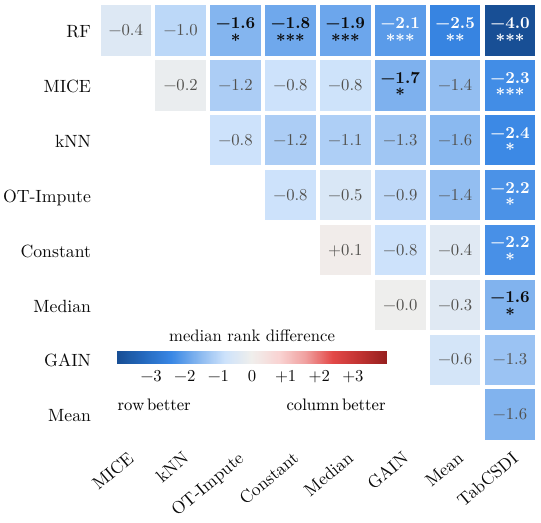}
    \caption{Pairwise comparison of imputation methods by median difference of consensus rank (row $-$ column). Stars: Wilcoxon signed-rank test, Holm-corrected over the 36 pairs.}
    \label{fig:pairwise_imputers}
\end{figure}

\subsection{Further References and Missingness Mechanisms}
\label{subsec:more_figures}
\begin{figure}[h]
    \centering
    \includegraphics[width=\linewidth]{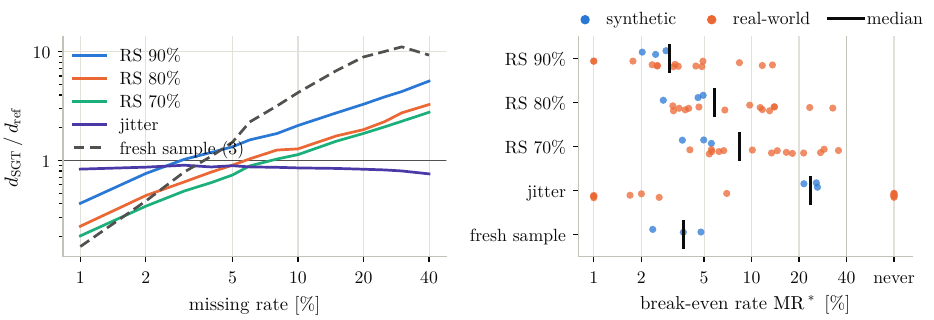}
    \caption{Shuffled ground truth versus reference perturbations (VR, MAR). Left: median over datasets of $d_{\SGT} / d_{\mathrm{ref}}$ (log-ratio averaged over the 12 measures) for random subsamples of 90, 80, and 70\%, RMSE-matched jitter, and fresh samples (synthetic manifolds only). Right: break-even rate $\MR^*$ for each dataset and reference. ``Never'': the reference is not exceeded up to 40\% missingness.}
    \label{fig:references}
\end{figure}

\begin{figure}[h]
    \centering
    \includegraphics[width=\linewidth]{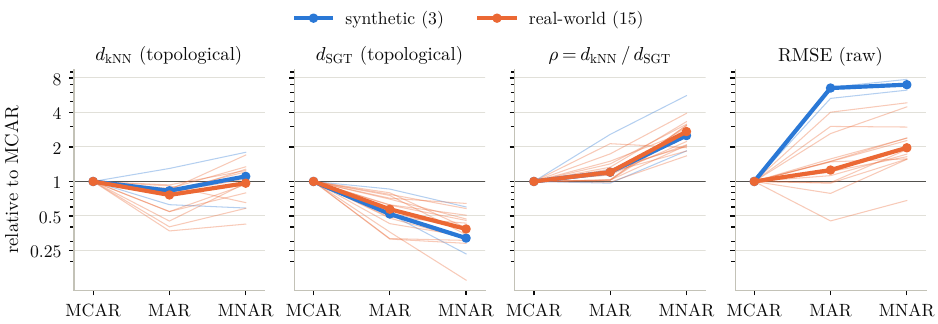}
    \caption{Impact of the missingness mechanism ($k$NN, VR, 5/10/25\%): per dataset (thin lines) and median (thick lines), each quantity relative to its value under MCAR, geometric mean over rates, distances, and dimensions. Table~\ref{tab:mechanism} reports the values.}
    \label{fig:mechanism}
\end{figure}

Figure~\ref{fig:references} compares the shuffled ground truth with every reference of RQ1. Against subsamples of 90, 80, and 70\%, the median break-even rates across datasets are \vMRstarRSninetyMed, \vMRstarRSeightyMed, and \vMRstarRSseventyMed\%, respectively. For the manifolds, a fresh sample of the same size provides a reference for the actual sampling noise, yielding \vMRstarFreshMed\% (\vMRstarSynMed\% for an 80\% subsample). Against RMSE-matched jitter, the shuffled ground truth exceeds the reference only at a median missing rate of \vMRstarJitterMed\%, and never does so up to 40\% on \vMRstarJitterNever\ of the \vMRstarJitterN\ datasets. Figure~\ref{fig:mechanism} shows the effect of the missingness mechanism in RQ5 for each dataset.

\clearpage

\subsection{Additional Tables}
\label{subsec:tables}
The following tables report the values behind the main-text figures, followed by confidence intervals for the growth differences (Table~\ref{tab:growth_ci}) and interquartile ranges across datasets for each table entry.

\begin{table}[!hb]
    \centering
    \caption{Baseline performance relative to noise floor (MAR, 18 datasets). Entries show median ratios $d_{\SGT} / d_{\RS}$ and $d_{\CCA} / d_{\RS}$. $\MR^*$: missing-rate threshold where \SGT\ exceeds \RS. Stars: two-sided Wilcoxon signed-rank test, Holm family = the 12 measures of each column. $^{*}$, $^{**}$, $^{***}$: Holm-corrected $p < .05$, $.01$, $.001$.}
    \label{tab:baseline}
    \small
    \setlength{\tabcolsep}{10pt}
    \begin{tabular}{r@{\,}l cccc ccc c}
        \toprule
        \multicolumn{2}{c}{} & \multicolumn{4}{c}{$d_{\SGT}/d_{\RS}$} & \multicolumn{3}{c}{$d_{\CCA}/d_{\RS}$} & \\
        \cmidrule(lr){3-6}\cmidrule(lr){7-9}
        \multicolumn{2}{c}{Measure} & 5\% & 10\% & 25\% & 40\% & 5\% & 10\% & 25\% & $\MR^*$ \\
        \midrule
        \WS & \Hd{0} & 0.81 & 1.56 & 3.82\sig{***} & 6.38\sig{***} & 2.14\sig{***} & 3.70\sig{***} & 5.25\sig{**} & 6.3\% \\
        \WS & \Hd{1} & 0.91 & 1.65\sig{*} & 4.46\sig{***} & 7.27\sig{***} & 1.32\sig{*} & 2.13\sig{***} & 3.17\sig{**} & 5.7\% \\
        \WS & \Hd{2} & 0.89 & 1.53\sig{*} & 4.72\sig{***} & 9.19\sig{***} & 1.07 & 1.52\sig{**} & 1.94\sig{**} & 6.1\% \\
        \BN & \Hd{0} & 1.04 & 1.28 & 1.51 & 1.43\sig{*} & 2.44\sig{*} & 2.04\sig{**} & 3.12\sig{*} & 2.8\% \\
        \BN & \Hd{1} & 1.16 & 1.14 & 1.30\sig{**} & 1.40\sig{***} & 1.08 & 1.08 & 1.57\sig{*} & 3.4\% \\
        \BN & \Hd{2} & 1.10 & 1.25 & 1.39\sig{**} & 1.48\sig{***} & 0.96 & 1.12 & 1.31 & 2.9\% \\
        \PL & \Hd{0} & 0.53 & 1.41 & 2.49 & 5.42\sig{*} & 3.94 & 1.69 & 5.59 & 4.2\% \\
        \PL & \Hd{1} & 1.07 & 1.20 & 1.65\sig{***} & 1.88\sig{***} & 1.02 & 1.27 & 2.39\sig{**} & 3.5\% \\
        \PL & \Hd{2} & 1.05 & 1.25 & 1.60\sig{**} & 1.92\sig{***} & 1.03 & 1.37 & 1.71\sig{*} & 4.7\% \\
        \PI & \Hd{0} & 0.53\sig{**} & 1.14 & 2.70\sig{***} & 3.90\sig{***} & 1.62\sig{***} & 2.70\sig{***} & 4.10\sig{**} & 8.9\% \\
        \PI & \Hd{1} & 0.83 & 1.29\sig{**} & 2.48\sig{***} & 3.42\sig{***} & 1.08 & 1.74\sig{***} & 2.45\sig{**} & 6.6\% \\
        \PI & \Hd{2} & 0.94 & 1.29\sig{**} & 2.56\sig{***} & 3.20\sig{***} & 0.91 & 1.10 & 1.33\sig{**} & 6.0\% \\
        \bottomrule
    \end{tabular}
\end{table} \begin{table}[!hb]
    \centering
    \caption{Imputation performance relative to $d_{\SGT}$ and $d_{\RS}$ (VR, MAR, 5/10/25\%, 18 datasets). Stars: Wilcoxon signed-rank test (one-sided vs.\ \SGT, two-sided vs.\ \RS), Holm family = the 40 tests of each block. $^{*}$, $^{**}$, $^{***}$: Holm-corrected $p < .05$, $.01$, $.001$. \RMSE: mean rank by RMSE on the same imputations (all datasets), a reference only.}
    \label{tab:imputation}
    \small
    \setlength{\tabcolsep}{3.5pt}
    \begin{tabular}{l cccc cccc cccc}
        \toprule
        & \multicolumn{4}{c}{Mean rank $\downarrow$} & \multicolumn{4}{c}{$d_{\TOPO} / d_{\SGT}$} & \multicolumn{4}{c}{$d_{\TOPO} / d_{\RS}$} \\
        \cmidrule(lr){2-5}\cmidrule(lr){6-9}\cmidrule(lr){10-13}
        Imputer & All & Syn. & Real & \RMSE & \WS & \BN & \PL & \PI & \WS & \BN & \PL & \PI \\
        \midrule
        RF        & \textbf{1.75} & \textbf{1.33} & \textbf{1.83} & \textbf{2.03} & 0.38\sig{***} & 0.80\sig{*}  & 0.67\sig{**}  & 0.57\sig{**} & 0.69\sig{**} & 0.84        & 0.50 & 0.77\sig{**} \\
        MICE      & 3.58          & 2.00          & 3.90          & 3.17          & 0.54\sig{***} & 0.80\sig{**} & 0.81\sig{***} & 0.70\sig{**} & 0.79         & 0.89        & 0.71 & 0.89 \\
        $k$NN     & 3.81          & 2.67          & 4.03          & 2.08          & 0.47\sig{**}  & 0.75\sig{**} & 0.65\sig{***} & 0.68\sig{*}  & 0.82         & 0.86        & 0.51 & 0.84 \\
        OT-Impute & 4.75          & 4.67          & 4.77          & 4.47          & 0.42\sig{**}  & 0.81\sig{**} & 0.57\sig{***} & 0.63         & 0.87         & 0.86        & 0.62 & 0.97 \\
        Constant  & 5.39          & 5.67          & 5.33          & 5.08          & 0.51\sig{**}  & 0.91         & 0.87          & 0.71         & 0.97         & 1.00        & 0.94 & 1.02 \\
        Median    & 5.47          & 7.33          & 5.10          & 7.39          & 0.54\sig{**}  & 0.92         & 0.90          & 0.74         & 0.96         & 1.00        & 0.85 & 0.97 \\
        GAIN      & 6.06          & 4.67          & 6.33          & 6.58          & 0.69\sig{**}  & 0.85         & 0.86          & 0.82\sig{*}  & 0.93         & 0.99        & 0.87 & 1.00 \\
        Mean      & 6.42          & 7.67          & 6.17          & 7.47          & 0.55\sig{*}   & 0.92         & 0.91          & 0.70         & 1.02         & 1.02        & 0.94 & 1.03 \\
        TabCSDI   & 7.78          & 9.00          & 7.53          & 6.72          & 0.92          & 1.41         & 1.49          & 0.98         & 1.39         & 1.69\sig{*} & 1.79 & 1.19 \\
        \midrule
        No imputation & -- & -- & -- & -- & 0.54 & 0.98 & 1.11 & 0.75 & 1.01 & 1.14 & 1.13 & 0.89 \\
        \bottomrule
    \end{tabular}
\end{table} \begin{table}[t]
    \centering
    \caption{Topological error relative to raw imputation error ($k$NN, VR, MAR, 1--40\%). $\Delta\beta_{\mathrm{ref}} = \beta_{\TOPO} - \beta_{\mathrm{ref}}$ for $\mathrm{ref} = \RMSE$, $e_\infty$, \MAE; $r$ is the matched-pairs rank-biserial correlation and ``Slower'' the number of datasets with $\Delta\beta_{\RMSE} < 0$; $\rho = d_{\TOPO} / d_{\SGT}$ is the relative topological error (medians). Stars (real-world): Wilcoxon signed-rank test, Holm family = the 12 measures of each $\Delta\beta$ column. $^{*}$, $^{**}$, $^{***}$: Holm-corrected $p < .05$, $.01$, $.001$.}
    \label{tab:growth}
    \small
    \setlength{\tabcolsep}{3pt}
    \begin{tabular}{r@{\,}l cccc cccccc}
        \toprule
        \multicolumn{2}{c}{} & \multicolumn{4}{c}{Synthetic (3)} & \multicolumn{6}{c}{Real-world (15)} \\
        \cmidrule(lr){3-6}\cmidrule(lr){7-12}
        \multicolumn{2}{c}{Measure} & $\Delta\beta_{\RMSE}$ & $\Delta\beta_{e_\infty}$ & $\Delta\beta_{\MAE}$ & $\rho$ & $\Delta\beta_{\RMSE}$ & $\Delta\beta_{e_\infty}$ & $\Delta\beta_{\MAE}$ & $r$ & Slower & $\rho$ \\
        \midrule
        \WS & \Hd{0} & $-0.55$ & $-0.23$ & $-1.02$ & 0.04 & $+0.48$\sig{*} & $+0.83$\sig{**} & $-0.06$ & $+0.83$ & 1/15 & 0.46 \\
        \WS & \Hd{1} & $-0.36$ & $-0.02$ & $-0.85$ & 0.24 & $+0.03$ & $+0.46$\sig{**} & $-0.50$\sig{***} & $+0.18$ & 6/15 & 0.75 \\
        \WS & \Hd{2} & $-0.11$ & $+0.26$ & $-0.62$ & 0.22 & $-0.03$ & $+0.33$\sig{**} & $-0.61$\sig{***} & $-0.10$ & 8/15 & 0.74 \\
        \BN & \Hd{0} & $-0.44$ & $-0.18$ & $-0.91$ & 0.13 & $-0.20$\sig{*} & $+0.16$ & $-0.73$\sig{***} & $-0.82$ & 12/15 & 0.76 \\
        \BN & \Hd{1} & $-0.50$ & $-0.13$ & $-1.01$ & 0.51 & $-0.41$\sig{***} & $-0.10$ & $-0.96$\sig{***} & $-1.00$ & 15/15 & 0.87 \\
        \BN & \Hd{2} & $-0.05$ & $+0.22$ & $-0.51$ & 0.50 & $-0.48$\sig{**} & $-0.10$ & $-1.01$\sig{***} & $-0.95$ & 14/15 & 0.93 \\
        \PL & \Hd{0} & $+0.50$ & $+0.87$ & $-0.01$ & 0.08 & $+0.36$ & $+0.76$\sig{**} & $-0.20$ & $+0.65$ & 3/15 & 0.51 \\
        \PL & \Hd{1} & $-0.22$ & $+0.15$ & $-0.73$ & 0.49 & $-0.21$\sig{*} & $+0.12$ & $-0.76$\sig{***} & $-0.83$ & 14/15 & 0.79 \\
        \PL & \Hd{2} & $+0.26$ & $+0.53$ & $-0.20$ & 0.38 & $-0.25$ & $+0.11$ & $-0.78$\sig{***} & $-0.75$ & 13/15 & 0.89 \\
        \PI & \Hd{0} & $-0.50$ & $-0.19$ & $-0.96$ & 0.12 & $+0.47$\sig{*} & $+0.88$\sig{***} & $-0.07$ & $+0.80$ & 3/15 & 0.63 \\
        \PI & \Hd{1} & $-0.49$ & $-0.16$ & $-0.98$ & 0.29 & $+0.05$ & $+0.36$\sig{*} & $-0.51$\sig{***} & $-0.12$ & 7/15 & 0.92 \\
        \PI & \Hd{2} & $-0.26$ & $+0.11$ & $-0.77$ & 0.67 & $-0.15$ & $+0.15$ & $-0.71$\sig{***} & $-0.65$ & 11/15 & 0.93 \\
        \bottomrule
    \end{tabular}
\end{table} \begin{table}[t]
    \centering
    \caption{Impact of the missingness mechanism ($k$NN, VR, 5, 10, 25\%). Median geometric mean across datasets, missing rates, distances, and dimensions. $\rho = d_{\TOPO} / d_{\SGT}$: relative topological error. $p$: Friedman test across mechanisms (real-world), one test per row, uncorrected.}
    \label{tab:mechanism}
    \small
    \setlength{\tabcolsep}{5pt}
    \begin{tabular}{l ccc cccc}
        \toprule
        & \multicolumn{3}{c}{Synthetic (3)} & \multicolumn{4}{c}{Real-world (15)} \\
        \cmidrule(lr){2-4}\cmidrule(lr){5-8}
        & MCAR & MAR & MNAR & MCAR & MAR & MNAR & $p$ \\
        \midrule
        $\rho = d_{\TOPO} / d_{\SGT}$ & 0.12 & 0.18 & 0.40 & 0.58 & 0.75 & 1.43 & $<.001$ \\
        \quad datasets with $\rho > 1$ & 0/3 & 0/3 & 0/3 & 0/15 & 1/15 & 12/15 &  \\
        \quad 5\% missing & 0.11 & 0.21 & 0.74 & 0.62 & 0.78 & 1.50 &  \\
        \quad 25\% missing & 0.13 & 0.12 & 0.19 & 0.69 & 0.73 & 1.19 &  \\
        \midrule
        $d_{\TOPO} / d_{\RS}$ & 0.72 & 0.53 & 0.73 & 1.08 & 0.83 & 1.15 & $<.001$ \\
        $d_{\SGT}/d_{\RS}$ & 5.65 & 3.19 & 1.81 & 1.67 & 1.04 & 0.82 & $<.001$ \\
        \midrule
        RMSE & 0.04 & 0.23 & 0.28 & 0.21 & 0.27 & 0.40 & $<.001$ \\
        MAE & 0.01 & 0.07 & 0.08 & 0.05 & 0.06 & 0.11 & $<.001$ \\
        \bottomrule
    \end{tabular}
\end{table} \begin{table}[t]
    \centering
    \caption{Filtration robustness ($k$NN, MAR, 5--25\%). Median elasticity $\beta$ of topological error; KD uses the median-heuristic bandwidth. 29 of 216 (dataset, measure, dimension) cells in which a filtration has no features (distance 0 at every rate; 28 of them KD) are left out for all three filtrations. Stars (real-world): Wilcoxon signed-rank test vs.\ VR, Holm family = the 24 tests of the $\beta$ rows and the 2 tests of the $\rho$ row. $^{*}$, $^{**}$, $^{***}$: Holm-corrected $p < .05$, $.01$, $.001$. Mean ranks of $\beta$: Friedman $p = .76$ (synthetic), $p < .001$ (real). $\rho = d_{\TOPO} / d_{\SGT}$: relative topological error of the same filtration, geometric mean over rates and measures, median over datasets.}
    \label{tab:filtration}
    \small
    \setlength{\tabcolsep}{10pt}
    \begin{tabular}{r@{\,}l ccc ccc}
        \toprule
        \multicolumn{2}{c}{} & \multicolumn{3}{c}{Synthetic (3)} & \multicolumn{3}{c}{Real-world (15)} \\
        \cmidrule(lr){3-5}\cmidrule(lr){6-8}
        \multicolumn{2}{c}{Measure} & VR & DTM & KD & VR & DTM & KD \\
        \midrule
        \WS & \Hd{0} & \textbf{0.09} & 0.43          & 0.40          & 1.19 & 0.40\sig{**}     & \textbf{0.35}\sig{**} \\
        \WS & \Hd{1} & 0.50          & \textbf{0.41} & 0.60          & 0.71 & 0.10\sig{**}     & \textbf{$-$0.02}\sig{**} \\
        \WS & \Hd{2} & 0.87          & \textbf{0.45} & 1.45          & 0.47 & \textbf{$-$0.13} & $-$0.04 \\
        \BN & \Hd{0} & 0.51          & 0.93          & \textbf{0.15} & 0.46 & \textbf{0.28}    & 0.64 \\
        \BN & \Hd{1} & \textbf{0.53} & 0.67          & 0.75          & 0.11 & 0.17             & \textbf{0.00} \\
        \BN & \Hd{2} & 1.11          & \textbf{0.77} & 1.45          & 0.05 & \textbf{$-$0.02} & 0.00 \\
        \PL & \Hd{0} & 0.97          & 0.96          & \textbf{0.00} & 1.32 & \textbf{0.29}    & 0.68 \\
        \PL & \Hd{1} & 1.27          & 0.69          & \textbf{0.61} & 0.31 & 0.15             & \textbf{0.00}\sig{**} \\
        \PL & \Hd{2} & 1.89          & \textbf{1.13} & 2.39          & 0.17 & \textbf{0.00}    & \textbf{0.00} \\
        \PI & \Hd{0} & \textbf{0.41} & 0.65          & 0.49          & 1.10 & 0.84\sig{*}      & \textbf{0.74}\sig{*} \\
        \PI & \Hd{1} & 0.30          & 0.26          & \textbf{0.18} & 0.55 & 0.15\sig{**}     & \textbf{$-$0.03}\sig{**} \\
        \PI & \Hd{2} & 0.33          & \textbf{0.11} & 3.29          & 0.38 & $-$0.09          & \textbf{$-$0.17} \\
        \midrule
        \multicolumn{2}{l}{Mean rank of $\beta$ $\downarrow$} & \textbf{1.83} & \textbf{1.83} & 2.33 & 2.87 & 1.67 & \textbf{1.47} \\
        \multicolumn{2}{l}{$\rho$ $\downarrow$} & 0.18 & 0.55 & 0.99 & 0.69 & 0.73 & 1.04\sig{*} \\
        \bottomrule
    \end{tabular}
\end{table} \begin{table}[h]
    \centering
    \caption{Growth of the topological error relative to RMSE and $e_\infty$ on the real-world datasets ($k$NN, VR, MAR): median $\Delta\beta$ over the 15 datasets with a distribution-free 95\% confidence interval of the median (order statistics; coverage 96.5\%). Log--log fit: elasticity fitted over the 13 missing rates (Table~\ref{tab:growth}); two-point: $\log(d(40\%) / d(5\%)) / \log 8$, which does not assume a constant elasticity.}
    \label{tab:growth_ci}
    \small
    \setlength{\tabcolsep}{2.8pt}
    \begin{tabular}{r@{\,}l cc cc}
        \toprule
        \multicolumn{2}{c}{} & \multicolumn{2}{c}{Log--log fit (1--40\%)} & \multicolumn{2}{c}{Two-point (5\% $\to$ 40\%)} \\
        \cmidrule(lr){3-4}\cmidrule(lr){5-6}
        \multicolumn{2}{c}{Measure} & $\Delta\beta_{\RMSE}$ & $\Delta\beta_{e_\infty}$ & $\Delta\beta_{\RMSE}$ & $\Delta\beta_{e_\infty}$ \\
        \midrule
        \WS & \Hd{0} & $+0.48$ {\footnotesize [$+0.24$, $+0.63$]} & $+0.83$ {\footnotesize [$+0.60$, $+0.98$]} & $+0.48$ {\footnotesize [$+0.27$, $+0.65$]} & $+0.89$ {\footnotesize [$+0.68$, $+1.12$]} \\
        \WS & \Hd{1} & $+0.03$ {\footnotesize [$-0.07$, $+0.22$]} & $+0.46$ {\footnotesize [$+0.23$, $+0.55$]} & $-0.03$ {\footnotesize [$-0.31$, $+0.19$]} & $+0.45$ {\footnotesize [$+0.10$, $+0.70$]} \\
        \WS & \Hd{2} & $-0.03$ {\footnotesize [$-0.21$, $+0.20$]} & $+0.33$ {\footnotesize [$+0.10$, $+0.58$]} & $-0.27$ {\footnotesize [$-0.52$, $-0.00$]} & $+0.23$ {\footnotesize [$-0.06$, $+0.42$]} \\
        \BN & \Hd{0} & $-0.20$ {\footnotesize [$-0.41$, $-0.09$]} & $+0.16$ {\footnotesize [$-0.03$, $+0.33$]} & $-0.23$ {\footnotesize [$-0.48$, $-0.10$]} & $+0.20$ {\footnotesize [$+0.06$, $+0.41$]} \\
        \BN & \Hd{1} & $-0.41$ {\footnotesize [$-0.64$, $-0.33$]} & $-0.10$ {\footnotesize [$-0.22$, $+0.03$]} & $-0.61$ {\footnotesize [$-0.77$, $-0.40$]} & $-0.22$ {\footnotesize [$-0.34$, $+0.08$]} \\
        \BN & \Hd{2} & $-0.48$ {\footnotesize [$-0.59$, $-0.36$]} & $-0.10$ {\footnotesize [$-0.24$, $+0.06$]} & $-0.64$ {\footnotesize [$-0.90$, $-0.38$]} & $-0.19$ {\footnotesize [$-0.56$, $+0.10$]} \\
        \PL & \Hd{0} & $+0.36$ {\footnotesize [$+0.01$, $+0.88$]} & $+0.76$ {\footnotesize [$+0.19$, $+1.25$]} & $+0.66$ {\footnotesize [$+0.27$, $+1.38$]} & $+1.06$ {\footnotesize [$+0.58$, $+1.88$]} \\
        \PL & \Hd{1} & $-0.21$ {\footnotesize [$-0.47$, $-0.15$]} & $+0.12$ {\footnotesize [$-0.05$, $+0.26$]} & $-0.40$ {\footnotesize [$-0.56$, $-0.23$]} & $+0.05$ {\footnotesize [$-0.16$, $+0.28$]} \\
        \PL & \Hd{2} & $-0.25$ {\footnotesize [$-0.44$, $-0.08$]} & $+0.11$ {\footnotesize [$-0.11$, $+0.26$]} & $-0.53$ {\footnotesize [$-0.81$, $-0.29$]} & $-0.06$ {\footnotesize [$-0.42$, $+0.20$]} \\
        \PI & \Hd{0} & $+0.47$ {\footnotesize [$+0.04$, $+0.63$]} & $+0.88$ {\footnotesize [$+0.55$, $+0.96$]} & $+0.52$ {\footnotesize [$+0.10$, $+0.71$]} & $+0.75$ {\footnotesize [$+0.63$, $+1.11$]} \\
        \PI & \Hd{1} & $+0.05$ {\footnotesize [$-0.35$, $+0.21$]} & $+0.36$ {\footnotesize [$+0.08$, $+0.61$]} & $+0.13$ {\footnotesize [$-0.34$, $+0.19$]} & $+0.46$ {\footnotesize [$+0.19$, $+0.70$]} \\
        \PI & \Hd{2} & $-0.15$ {\footnotesize [$-0.44$, $+0.02$]} & $+0.15$ {\footnotesize [$-0.10$, $+0.42$]} & $-0.22$ {\footnotesize [$-0.58$, $-0.06$]} & $+0.10$ {\footnotesize [$-0.17$, $+0.40$]} \\
        \bottomrule
    \end{tabular}
\end{table} \begin{table}[h]
    \centering
    \caption{Interquartile range across datasets of the ratios in Table~\ref{tab:baseline} (MAR).}
    \label{tab:baseline_iqr}
    \small
    \setlength{\tabcolsep}{3.5pt}
    \begin{tabular}{r@{\,}l cccc ccc}
        \toprule
        \multicolumn{2}{c}{} & \multicolumn{4}{c}{$d_{\SGT}/d_{\RS}$} & \multicolumn{3}{c}{$d_{\CCA}/d_{\RS}$} \\
        \cmidrule(lr){3-6}\cmidrule(lr){7-9}
        \multicolumn{2}{c}{Measure} & 5\% & 10\% & 25\% & 40\% & 5\% & 10\% & 25\% \\
        \midrule
        \WS & \Hd{0} & 0.38--1.90 & 0.73--3.74 & 1.67--11.41 & 2.87--22.62 & 1.84--3.21 & 3.09--4.50  & 5.15--5.63 \\
        \WS & \Hd{1} & 0.76--1.25 & 1.15--2.74 & 2.73--9.11  & 5.01--13.69 & 1.16--2.07 & 1.86--2.58  & 2.89--3.46 \\
        \WS & \Hd{2} & 0.77--1.49 & 1.24--4.12 & 2.83--27.89 & 6.11--27.09 & 0.85--1.58 & 1.27--2.03  & 1.66--2.42 \\
        \BN & \Hd{0} & 0.39--1.99 & 0.43--2.23 & 0.82--5.01  & 1.07--5.97  & 1.44--3.49 & 1.45--4.91  & 2.07--5.81 \\
        \BN & \Hd{1} & 0.89--1.32 & 0.90--1.55 & 1.10--1.72  & 1.25--2.10  & 0.90--1.47 & 0.94--1.52  & 1.33--1.61 \\
        \BN & \Hd{2} & 0.90--1.29 & 1.06--1.39 & 1.21--1.51  & 1.34--1.91  & 0.83--1.19 & 1.05--1.34  & 1.10--1.38 \\
        \PL & \Hd{0} & 0.02--2.63 & 0.28--5.72 & 0.63--14.29 & 1.32--16.44 & 0.19--9.95 & 0.02--12.57 & 1.54--18.61 \\
        \PL & \Hd{1} & 0.73--1.53 & 0.84--1.54 & 1.32--2.79  & 1.50--3.56  & 0.73--1.66 & 0.86--2.00  & 1.99--2.47 \\
        \PL & \Hd{2} & 0.91--1.24 & 1.14--1.62 & 1.36--1.78  & 1.62--2.22  & 0.78--1.40 & 1.05--1.75  & 1.26--1.93 \\
        \PI & \Hd{0} & 0.35--0.74 & 0.70--1.64 & 1.84--3.43  & 2.93--4.73  & 1.42--2.05 & 2.39--2.97  & 3.81--4.32 \\
        \PI & \Hd{1} & 0.71--0.98 & 1.13--1.48 & 1.94--3.47  & 2.83--5.51  & 0.95--1.63 & 1.44--2.17  & 2.03--2.73 \\
        \PI & \Hd{2} & 0.80--1.31 & 1.18--1.66 & 1.85--3.75  & 2.53--6.90  & 0.70--1.07 & 0.90--1.47  & 1.15--1.83 \\
        \bottomrule
    \end{tabular}
\end{table} \begin{table}[h]
    \centering
    \caption{Interquartile range across datasets of the ratios in Table~\ref{tab:imputation} (VR, MAR, 5/10/25\%).}
    \label{tab:imputation_iqr}
    \footnotesize
    \setlength{\tabcolsep}{2.5pt}
    \begin{tabular}{l cccc cccc}
        \toprule
        & \multicolumn{4}{c}{$d_{\TOPO} / d_{\SGT}$} & \multicolumn{4}{c}{$d_{\TOPO} / d_{\RS}$} \\
        \cmidrule(lr){2-5}\cmidrule(lr){6-9}
        Imputer & \WS & \BN & \PL & \PI & \WS & \BN & \PL & \PI \\
        \midrule
        RF            & 0.19--0.71 & 0.53--0.94 & 0.34--0.83 & 0.41--0.79 & 0.64--0.80 & 0.64--1.07 & 0.32--0.97 & 0.65--0.90 \\
        MICE          & 0.27--0.65 & 0.59--0.93 & 0.45--0.88 & 0.50--0.84 & 0.56--1.17 & 0.66--1.06 & 0.25--1.05 & 0.77--1.16 \\
        $k$NN         & 0.19--0.82 & 0.49--0.94 & 0.27--0.82 & 0.42--0.91 & 0.73--0.87 & 0.68--1.01 & 0.27--0.98 & 0.78--1.02 \\
        OT-Impute     & 0.18--0.87 & 0.58--0.94 & 0.33--0.76 & 0.43--1.05 & 0.68--1.01 & 0.73--1.08 & 0.32--0.93 & 0.81--1.14 \\
        Constant      & 0.31--0.73 & 0.80--0.98 & 0.57--0.97 & 0.55--0.97 & 0.83--1.33 & 0.80--1.58 & 0.35--2.36 & 0.87--1.11 \\
        Median        & 0.33--0.74 & 0.83--1.04 & 0.67--0.93 & 0.52--0.96 & 0.79--1.48 & 0.80--1.80 & 0.31--2.77 & 0.86--1.14 \\
        GAIN          & 0.37--0.90 & 0.70--1.02 & 0.64--0.96 & 0.59--0.94 & 0.80--1.61 & 0.79--1.25 & 0.47--1.36 & 0.88--1.12 \\
        Mean          & 0.36--0.70 & 0.85--1.13 & 0.57--0.98 & 0.57--0.93 & 0.85--1.49 & 0.79--1.86 & 0.32--2.90 & 0.93--1.11 \\
        TabCSDI       & 0.64--1.44 & 1.28--1.67 & 1.32--2.22 & 0.75--1.15 & 0.96--3.68 & 1.23--2.58 & 1.38--3.42 & 0.93--1.74 \\
        No imputation & 0.21--1.13 & 0.64--1.13 & 0.50--1.61 & 0.45--1.32 & 0.72--1.27 & 0.74--1.39 & 0.37--1.54 & 0.73--1.28 \\
        \bottomrule
    \end{tabular}
\end{table} \begin{table}[h]
    \centering
    \caption{Interquartile range across datasets of the entries in Table~\ref{tab:growth} ($k$NN, VR, MAR, 1--40\%).}
    \label{tab:growth_iqr}
    \footnotesize
    \setlength{\tabcolsep}{2.5pt}
    \begin{tabular}{r@{\,}l cccc cccc}
        \toprule
        \multicolumn{2}{c}{} & \multicolumn{4}{c}{Synthetic} & \multicolumn{4}{c}{Real-world} \\
        \cmidrule(lr){3-6}\cmidrule(lr){7-10}
        \multicolumn{2}{c}{Measure} & $\Delta\beta_{\RMSE}$ & $\Delta\beta_{e_\infty}$ & $\Delta\beta_{\MAE}$ & $\rho$ & $\Delta\beta_{\RMSE}$ & $\Delta\beta_{e_\infty}$ & $\Delta\beta_{\MAE}$ & $\rho$ \\
        \midrule
        \WS & \Hd{0} & -0.57---0.50 & -0.26---0.17 & -1.06---0.98 & 0.04--0.05 & 0.25--0.62   & 0.61--0.97  & -0.29--0.07  & 0.21--0.75 \\
        \WS & \Hd{1} & -0.42---0.32 & -0.07---0.02 & -0.92---0.80 & 0.23--0.26 & -0.05--0.21  & 0.27--0.54  & -0.61---0.32 & 0.53--0.96 \\
        \WS & \Hd{2} & -0.34--0.09  & 0.01--0.40   & -0.84---0.40 & 0.15--0.29 & -0.18--0.15  & 0.14--0.56  & -0.71---0.42 & 0.54--0.95 \\
        \BN & \Hd{0} & -0.58---0.37 & -0.27---0.07 & -1.07---0.85 & 0.12--0.17 & -0.38---0.11 & -0.02--0.30 & -0.93---0.63 & 0.47--1.01 \\
        \BN & \Hd{1} & -0.51---0.38 & -0.16---0.07 & -1.01---0.87 & 0.51--0.66 & -0.62---0.35 & -0.21--0.00 & -1.14---0.87 & 0.82--0.97 \\
        \BN & \Hd{2} & -0.37--0.01  & -0.07--0.32  & -0.85---0.48 & 0.33--0.57 & -0.58---0.36 & -0.22--0.03 & -1.11---0.89 & 0.80--0.99 \\
        \PL & \Hd{0} & 0.13--0.59   & 0.49--0.90   & -0.37--0.10  & 0.05--0.14 & 0.10--0.71   & 0.37--1.09  & -0.43--0.21  & 0.19--0.65 \\
        \PL & \Hd{1} & -0.33--0.63  & 0.02--0.94   & -0.83--0.14  & 0.46--0.60 & -0.37---0.16 & -0.04--0.23 & -0.92---0.68 & 0.77--0.96 \\
        \PL & \Hd{2} & -0.15--0.29  & 0.15--0.60   & -0.63---0.20 & 0.24--0.57 & -0.42---0.14 & -0.08--0.24 & -0.94---0.67 & 0.81--1.03 \\
        \PI & \Hd{0} & -0.53---0.46 & -0.21---0.14 & -1.02---0.94 & 0.11--0.13 & 0.11--0.62   & 0.59--0.95  & -0.40--0.09  & 0.33--0.88 \\
        \PI & \Hd{1} & -0.61---0.42 & -0.26---0.12 & -1.11---0.89 & 0.24--0.46 & -0.32--0.19  & 0.13--0.53  & -0.83---0.35 & 0.76--1.05 \\
        \PI & \Hd{2} & -0.50--0.01  & -0.15--0.32  & -1.00---0.48 & 0.19--0.73 & -0.38---0.01 & -0.03--0.37 & -0.95---0.54 & 0.73--1.00 \\
        \bottomrule
    \end{tabular}
\end{table} \clearpage

\subsection{Break-Even Rates}
\label{subsec:mrstar}
\begin{table}[h]
    \centering
    \caption{Break-even rate $\MR^*$ per dataset: smallest missing rate at which $d_{\SGT}$ exceeds the reference, with the log-ratio averaged over the 12 measures (VR, MAR, log-interpolated over 13 rates; Jitter: RMSE-matched jitter, Fresh: fresh sample of the manifold). $\leq$1\%: exceeded at the lowest rate; $>$40\%: never exceeded.}
    \label{tab:mrstar}
    \small
    \setlength{\tabcolsep}{4pt}
    \begin{tabular}{l l ccccc}
        \toprule
        Dataset & Type & \RS\ 80\% & \RS\ 70\% & \RS\ 90\% & Jitter & Fresh \\
        \midrule
        Sphere                      & Synthetic   & 4.6\%  & 5.0\%  & 2.5\%     & 25.8\%    & 4.8\% \\
        Swiss Roll                  & Synthetic   & 2.8\%  & 3.6\%  & 2.0\%     & 21.5\%    & 2.4\% \\
        Torus                       & Synthetic   & 4.9\%  & 5.6\%  & 2.9\%     & 26.2\%    & 3.7\% \\
        Boston Weather Data         & Time series & 13.0\% & 14.6\% & 8.4\%     & $>$40\%   & -- \\
        Hungarian Chickenpox        & Time series & 23.4\% & 28.9\% & 11.7\%    & 2.0\%     & -- \\
        Indian Stock Market         & Time series & 4.0\%  & 6.7\%  & 3.3\%     & $>$40\%   & -- \\
        RMFTSA LA Data              & Time series & 11.7\% & 16.6\% & 2.5\%     & 1.7\%     & -- \\
        Stock                       & Time series & 3.5\%  & 4.1\%  & $\leq$1\% & $\leq$1\% & -- \\
        Treasury                    & Time series & 4.6\%  & 6.2\%  & 3.4\%     & $>$40\%   & -- \\
        Weather Izmir               & Time series & 3.8\%  & 21.4\% & 4.9\%     & $\leq$1\% & -- \\
        Concrete Data               & Regression  & 3.2\%  & 5.4\%  & $\leq$1\% & $\leq$1\% & -- \\
        Red Wine Quality            & Regression  & 9.7\%  & 13.4\% & 3.2\%     & $>$40\%   & -- \\
        White Wine Quality          & Regression  & 14.0\% & 5.6\%  & 2.5\%     & 2.6\%     & -- \\
        Air Quality and Pollution   & Classif.    & 32.7\% & 35.6\% & 13.6\%    & $>$40\%   & -- \\
        Debutanizer                 & Classif.    & 3.2\%  & 5.6\%  & 1.8\%     & $>$40\%   & -- \\
        Diabetes                    & Classif.    & 13.9\% & 27.4\% & 4.4\%     & 7.0\%     & -- \\
        Football Player Position    & Classif.    & 11.4\% & 18.1\% & 4.8\%     & $\leq$1\% & -- \\
        Gender Recognition by Voice & Classif.    & 6.8\%  & 10.1\% & 2.3\%     & $>$40\%   & -- \\
        \bottomrule
    \end{tabular}
\end{table} 
\clearpage
\subsection{Quality of the Elasticity Fits}
\label{subsec:growth_fit}
\begin{table}[h]
    \centering
    \caption{Quality of the elasticity fits ($k$NN, VR, MAR, 13 rates): median $R^2$ of the log--log fit, number of datasets with $R^2 < 0.8$ (elasticity flagged as unreliable), and median growth ratio $d(40\%) / d(5\%)$.}
    \label{tab:growth_fit}
    \small
    \begin{tabular}{r@{\,}l ccc ccc}
        \toprule
        \multicolumn{2}{c}{} & \multicolumn{3}{c}{Synthetic} & \multicolumn{3}{c}{Real-world} \\
        \cmidrule(lr){3-5}\cmidrule(lr){6-8}
        \multicolumn{2}{c}{Measure} & $R^2$ & $R^2 < 0.8$ & $\frac{d(40\%)}{d(5\%)}$ & $R^2$ & $R^2 < 0.8$ & $\frac{d(40\%)}{d(5\%)}$ \\
        \midrule
        \WS        & \Hd{0} & 0.48 & 3/3 & 5.62  & 0.99 & 1/15  & 12.76 \\
        \WS        & \Hd{1} & 0.98 & 0/3 & 3.64  & 0.99 & 0/15  & 4.44 \\
        \WS        & \Hd{2} & 0.93 & 1/3 & 6.47  & 0.96 & 2/15  & 2.91 \\
        \BN        & \Hd{0} & 0.80 & 1/3 & 4.70  & 0.79 & 8/15  & 2.93 \\
        \BN        & \Hd{1} & 0.93 & 1/3 & 3.62  & 0.75 & 11/15 & 1.29 \\
        \BN        & \Hd{2} & 0.95 & 1/3 & 8.96  & 0.61 & 15/15 & 1.22 \\
        \PL        & \Hd{0} & 0.66 & 2/3 & 5.88  & 0.57 & 14/15 & 23.83 \\
        \PL        & \Hd{1} & 0.84 & 0/3 & 9.93  & 0.87 & 5/15  & 1.82 \\
        \PL        & \Hd{2} & 0.78 & 2/3 & 31.87 & 0.75 & 9/15  & 1.62 \\
        \PI        & \Hd{0} & 0.79 & 2/3 & 4.80  & 0.97 & 0/15  & 10.20 \\
        \PI        & \Hd{1} & 0.95 & 1/3 & 2.07  & 0.95 & 0/15  & 4.44 \\
        \PI        & \Hd{2} & 0.60 & 2/3 & 2.21  & 0.94 & 2/15  & 2.74 \\
        \RMSE      &        & 1.00 & 0/3 & 7.96  & 0.98 & 0/15  & 4.98 \\
        \MAE       &        & 1.00 & 0/3 & 22.00 & 0.99 & 0/15  & 15.15 \\
        $e_\infty$ &        & 0.99 & 0/3 & 4.38  & 0.83 & 6/15  & 1.89 \\
        \bottomrule
    \end{tabular}
\end{table} 
\clearpage
\subsection{Tightness of the Stability Bound}
\label{subsec:tightness}
\begin{figure}[h]
    \centering
    \includegraphics[width=0.62\linewidth]{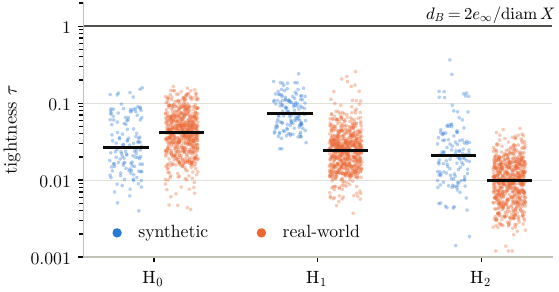}
    \caption{Tightness $\tau = d_B / (2 e_\infty / \operatorname{diam}(X))$ of the Rips stability bound per seed ($k$NN, VR, all mechanisms and rates), with bars showing medians. $\tau \leq 1$ in all settings.}
    \label{fig:tightness}
\end{figure}

Figure~\ref{fig:tightness} reports the tightness $\tau \coloneqq d_B / (2 e_\infty / \operatorname{diam}(X))$ for every seed of the $k$NN imputations in the growth and mechanism analyses (VR, all mechanisms and missing rates). It measures the bottleneck distance relative to the bound from Section~\ref{sec:ph}, using the normalized diagram scale. The bound holds in all \vTauN\ settings ($\tau \leq \vTauMax$). The median tightness is \vTauMedZero, \vTauMedOne, and \vTauMedTwo\ in \Hd{0}, \Hd{1}, and \Hd{2}, respectively, and $\tau < 0.1$ in \vTauBelowTenth\% of settings. The bound is attained only when the worst-displaced point determines a feature's birth or death, whereas imputation moves most points by less than $e_\infty$.

\clearpage
\subsection{Dataset Properties}
\label{subsec:rq4}
Table~\ref{tab:rq4} summarizes the properties behind RQ4. Cross-validated $R^2$ from a $k$NN regression of each feature on the others correlates even more strongly with relative topological error than linear redundancy does ($r_s = \vRqfourKnnSpearman$, $p \vRqfourKnnSpearmanP$). In contrast, the TwoNN intrinsic dimension~\citep{Facco2017} shows no significant correlation ($r_s = \vRqfourTwonnSpearman$, $p \vRqfourTwonnSpearmanP$).

\begin{table}[h]
    \centering
    \caption{Dataset properties and relative topological error $\rho$ ($k$NN, VR, MAR): linear and $k$NN-regression redundancy (mean $R^2$ of predicting each feature from the others), TwoNN intrinsic dimension, and RMSE (geometric mean over 13 rates).}
    \label{tab:rq4}
    \footnotesize
    \setlength{\tabcolsep}{4pt}
    \begin{tabular}{l l ccccc}
        \toprule
        Dataset & Type & $R^2_\text{lin}$ & $R^2_{k\mathrm{NN}}$ & ID$_\text{TwoNN}$ & \RMSE & $\rho$ \\
        \midrule
        Sphere                      & Synthetic   & 1.00 & 0.99 & 2.0  & 0.155 & 0.18 \\
        Torus                       & Synthetic   & 1.00 & 0.99 & 1.9  & 0.189 & 0.22 \\
        Swiss Roll                  & Synthetic   & 1.00 & 0.99 & 2.0  & 0.185 & 0.29 \\
        Stock                       & Time series & 0.83 & 0.95 & 3.6  & 0.190 & 0.28 \\
        Treasury                    & Time series & 0.98 & 0.99 & 3.5  & 0.139 & 0.31 \\
        Indian Stock Market         & Time series & 0.84 & 0.94 & 3.0  & 0.248 & 0.45 \\
        Weather Izmir               & Time series & 0.53 & 0.54 & 5.8  & 0.203 & 0.64 \\
        Boston Weather Data         & Time series & 0.83 & 0.76 & 7.5  & 0.241 & 0.73 \\
        Hungarian Chickenpox        & Time series & 0.59 & 0.54 & 11.9 & 0.090 & 0.85 \\
        RMFTSA LA Data              & Time series & 0.79 & 0.71 & 6.8  & 0.203 & 0.86 \\
        Concrete Data               & Regression  & 0.75 & 0.64 & 1.1  & 0.217 & 0.53 \\
        White Wine Quality          & Regression  & 0.50 & 0.43 & 3.4  & 0.291 & 0.91 \\
        Red Wine Quality            & Regression  & 0.57 & 0.50 & 3.3  & 0.315 & 0.92 \\
        Gender Recognition by Voice & Classif.    & 0.83 & 0.76 & 6.1  & 0.224 & 0.46 \\
        Debutanizer                 & Classif.    & 0.52 & 0.61 & 3.9  & 0.281 & 0.68 \\
        Football Player Position    & Classif.    & 0.36 & 0.43 & 7.6  & 0.238 & 0.84 \\
        Diabetes                    & Classif.    & 0.25 & 0.23 & 5.7  & 0.265 & 1.05 \\
        Air Quality and Pollution   & Classif.    & 0.62 & 0.60 & 7.5  & 0.153 & 1.18 \\
        \bottomrule
    \end{tabular}
\end{table} \clearpage

\subsection{Feature-less Cells and Smoothing Parameters of DTM and KD}
\label{subsec:filtration_sweep}
RQ6 excludes the \vFiltEmptyCells\ (dataset, measure, dimension) cells where at least one filtration has no features, a rule set after inspecting the KD diagrams. With all cells, DTM and KD grow more slowly than VR on real-world data ($\Delta\beta = \vFiltAllDtmBetaDiff$ [\vFiltAllDtmBetaDiffLo, \vFiltAllDtmBetaDiffHi] and \vFiltAllKdBetaDiff\ [\vFiltAllKdBetaDiffLo, \vFiltAllKdBetaDiffHi], median $\beta = \vFiltAllDtmBetaReal$ and \vFiltAllKdBetaReal\ vs.\ \vFiltAllVrBetaReal). KD's relative topological error drops from \vFiltKdRhoReal\ to \vFiltAllKdRhoReal, and its ratio to VR, \vFiltAllKdRhoRatio\ [\vFiltAllKdRhoRatioLo, \vFiltAllKdRhoRatioHi], is no longer significant (Holm $p \vFiltAllKdRhoP$), because feature-less cells contribute ratios set by $\varepsilon$ rather than the data: 1 when the shuffled reference also has no features, and far below 1 otherwise. DTM's ratio is \vFiltAllDtmRhoRatio\ [\vFiltAllDtmRhoRatioLo, \vFiltAllDtmRhoRatioHi].

\begin{figure}[h]
    \centering
    \includegraphics[width=0.75\linewidth]{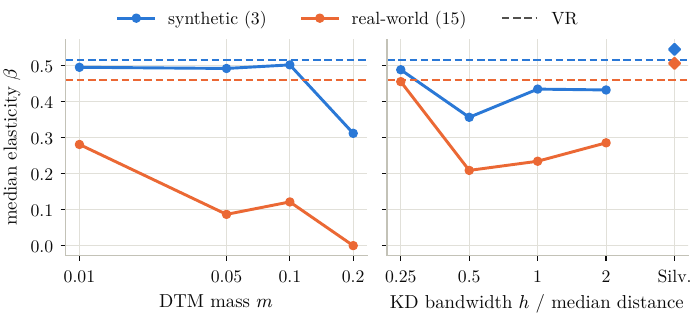}
    \caption{Median elasticity $\beta$ ($k$NN, MAR, 5--25\%) of DTM by mass $m$ and KD by bandwidth $h$ relative to the median pairwise distance. Diamond: Silverman's rule, dashed: VR.}
    \label{fig:filtration_sweep}
\end{figure}

Figure~\ref{fig:filtration_sweep} extends the RQ6 elasticity analysis to DTM with masses $m \in \{0.01, 0.05, 0.1, 0.2\}$ and to KD with bandwidths $h \in \{0.25, 0.5, 1, 2\}$ times the median pairwise distance, and Silverman's rule. Each variant excludes its own feature-less cells, so values differ slightly from Table~\ref{tab:filtration}. On real-world data, median elasticity spans \vSweepDtmBetaRealMin--\vSweepDtmBetaRealMax\ for DTM and \vSweepKdBetaRealMin--\vSweepKdBetaRealMax\ for KD, and Silverman's rule \vSweepKdSilvermanReal, close to VR. On the manifolds, all variants lie between \vSweepKdBetaSynMin\ and \vSweepDtmBetaSynMax, except the largest mass (\vSweepDtmBetaSynMin) and Silverman's rule (\vSweepKdSilvermanSyn). Only $m = 0.05$ and the median bandwidth have shuffled and subsampled references, so it reports stability only.

\clearpage
\subsection{Sensitivity to the Zero Offset}
\label{subsec:eps}
Table~\ref{tab:eps_sensitivity} repeats all analyses with the offset $\varepsilon$ for exact zeros in the log-ratios (Section~\ref{sec:setup}) set to 0.1\% and 10\% instead of 1\%. No result changes direction. The trade-off correlation weakens as the offset grows but remains significant, and KD's higher relative topological error loses significance only at 0.1\%.

\begin{table}[h]
    \centering
    \caption{Main results for offsets $\varepsilon$ of 0.1\%, 1\% (main text), and 10\% of the median positive value per group.}
    \label{tab:eps_sensitivity}
    \footnotesize
    \setlength{\tabcolsep}{4pt}
    \begin{tabular}{>{\raggedright\arraybackslash}p{0.34\linewidth} ccc}
        \toprule
        & $\varepsilon = 0.1\%$ & $1\%$ & $10\%$ \\
        \midrule
        Break-even rate $\MR^*$, median (synthetic / real-world, \%) & 4.6 / 9.8 & 4.6 / 9.7 & 4.4 / 9.6 \\
        $k$NN / matched jitter, median ratio (datasets below) & 0.61 (18) & 0.63 (18) & 0.67 (18) \\
        Mean consensus rank of RF / significant pairs of 36 & 1.75 / 12 & 1.75 / 12 & 1.75 / 12 \\
        $\Delta\beta_{\RMSE}$, \BN\ and \PL\ on \Hd{1}--\Hd{2} (range) & \ensuremath{-0.48} to \ensuremath{-0.20} & \ensuremath{-0.48} to \ensuremath{-0.21} & \ensuremath{-0.49} to \ensuremath{-0.27} \\
        \quad CIs of $\Delta\beta_{\RMSE}$ / $\Delta\beta_{e_\infty}$ containing zero (of 4) & 0 / 4 & 0 / 4 & 0 / 4 \\
        Trade-off: per-dataset $r_s$ across measures, median & \ensuremath{-0.44} ($p = .009$) & \ensuremath{-0.38} ($p = .009$) & \ensuremath{-0.27} ($p = .02$) \\
        Redundancy: $r_s$ (real-world) & \ensuremath{-0.66} ($p = .007$) & \ensuremath{-0.63} ($p = .01$) & \ensuremath{-0.60} ($p = .02$) \\
        Redundancy: $r_s$ (sweep) & \ensuremath{-0.93} ($p < .001$) & \ensuremath{-0.93} ($p < .001$) & \ensuremath{-0.93} ($p < .001$) \\
        Mechanism: $d_{\TOPO}$ under MAR relative to MCAR & 0.71 ($p < .001$) & 0.76 ($p < .001$) & 0.83 ($p < .001$) \\
        Mechanism: $d_{\TOPO}$ under MNAR relative to MCAR & 0.94 ($p = .56$) & 0.97 ($p = .68$) & 1.06 ($p = .85$) \\
        Filtration: $\Delta\beta$ of DTM / KD vs.\ VR & \ensuremath{-0.36} / \ensuremath{-0.39} & \ensuremath{-0.30} / \ensuremath{-0.39} & \ensuremath{-0.26} / \ensuremath{-0.35} \\
        \quad upper CI bounds of $\Delta\beta$ (DTM / KD) & \ensuremath{-0.17} / \ensuremath{-0.13} & \ensuremath{-0.17} / \ensuremath{-0.13} & \ensuremath{-0.13} / \ensuremath{-0.11} \\
        Filtration: $\rho$ of DTM relative to VR & 1.07 ($p = .45$) & 1.07 ($p = .49$) & 1.04 ($p = .56$) \\
        Filtration: $\rho$ of KD relative to VR & 1.35 (Holm $p = .10$) & 1.43 (Holm $p = .02$) & 1.37 (Holm $p = .01$) \\
        \bottomrule
    \end{tabular}
\end{table} \clearpage

\subsection{Betti-Number Recovery}
\label{subsec:betti}
For the synthetic manifolds, whose Betti numbers are known (torus $(1, 2, 1)$, sphere $(1, 0, 1)$, Swiss roll $(1, 0, 0)$), we count diagram features that either remain alive at the cutoff (infinite in the truncated filtration) or have persistence greater than $2c$. Here, $c$ is the 95\% quantile of the bottleneck distances between the clean diagram and those of 30 random half-size subsamples~\citep{Chazal2018}. The analysis includes all imputers and the imputation-free reference under all missingness mechanisms at 5, 10, and 25\%. On clean data, this rule recovers the torus and sphere exactly. For the Swiss roll, however, the Vietoris--Rips complex at the cutoff scale bridges gaps between the layers, producing three loops. We therefore compare its feature counts with those of the clean diagram instead.

\begin{figure}[h]
    \centering
    \includegraphics[width=\linewidth]{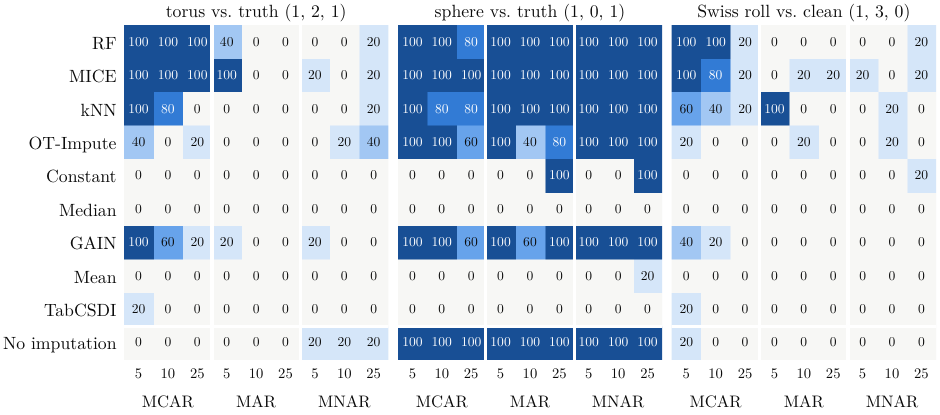}
    \caption{Share of seeds (\%) in which the Betti numbers in \Hd{0}--\Hd{2} match those of the manifold (torus and sphere) or the clean diagram (Swiss roll), by imputer, missingness mechanism, and missing rate (VR). Imputers follow the order of Figure~\ref{fig:imputation}.}
    \label{fig:betti}
\end{figure}

Figure~\ref{fig:betti} shows how often imputation preserves the Betti numbers. The sphere is recovered in most settings by the model-based and deep imputers, except TabCSDI, and by the imputation-free reference (Random Forest \vBettiRFSphere\%, MICE \vBettiMICESphere\%, $k$NN \vBettikNNSphere\%, and no imputation \vBettiNoimputationSphere\% of seeds). In contrast, the simple imputers almost never recover it (Mean \vBettiMeanSphere\%, Median \vBettiMedianSphere\%), as they collapse masked coordinates and create spurious components. The torus is harder to recover. MICE reproduces $(1, 2, 1)$ in \vBettiMICETorus\% of seeds, Random Forest in \vBettiRFTorus\%, and $k$NN in \vBettikNNTorus\%. Successful recovery occurs mostly under MCAR (\vBettiTorusMcar\% across methods), where the masked values are spread over the whole manifold, compared with \vBettiTorusMar\% under MAR and \vBettiTorusMnar\% under MNAR. The Swiss roll is the hardest case. Even MICE preserves the Betti numbers of the clean diagram in at most \vBettiMICESwiss\% of seeds.

\clearpage

\subsection{Within-Imputation Spread of MICE}
\label{subsec:mice_spread}
To separate the topological error from the variation across imputations, we generate \vSpreadDrawsMin\ MICE imputations using the same MAR mask on four datasets (Torus, Concrete Data, Treasury, and Diabetes). Table~\ref{tab:mice_spread} compares the pairwise distances between their persistence diagrams with their distances to the original diagram. For the bottleneck distance, the ratio ranges from \vSpreadBNMin\ to \vSpreadBNMax\ (median \vSpreadBNMed), meaning that two imputations can differ by almost as much as either differs from the original. The Wasserstein ratio is lower (median \vSpreadWSMed), particularly in \Hd{0}, suggesting that the imputations share a common deviation from the original that averaging over draws would not remove.

\begin{table}[h]
    \centering
    \caption{Within-imputation spread of MICE (VR, MAR): median distance between the diagrams of 10 independent draws, divided by the mean distance of the draws to the original diagram. Values near 1: the topological error is not larger than the variation between imputations.}
    \label{tab:mice_spread}
    \small
    \begin{tabular}{l l cccccc}
        \toprule
        Dataset & MR & \WS\ \Hd{0} & \WS\ \Hd{1} & \WS\ \Hd{2} & \BN\ \Hd{0} & \BN\ \Hd{1} & \BN\ \Hd{2} \\
        \midrule
        Concrete Data & 5\%  & 0.21 & 0.88 & 0.96 & 0.74 & 1.11 & 0.92 \\
        Concrete Data & 10\% & 0.16 & 0.77 & 0.93 & 0.70 & 0.98 & 1.00 \\
        Concrete Data & 25\% & 0.07 & 0.55 & 0.80 & 0.71 & 0.99 & 0.93 \\
        Diabetes      & 5\%  & 0.66 & 1.00 & 0.93 & 1.10 & 1.00 & 0.96 \\
        Diabetes      & 10\% & 0.42 & 0.98 & 0.98 & 1.13 & 1.03 & 0.95 \\
        Diabetes      & 25\% & 0.23 & 0.74 & 0.89 & 1.32 & 1.12 & 1.00 \\
        Torus         & 5\%  & 0.29 & 0.87 & 0.50 & 0.86 & 0.63 & 0.59 \\
        Torus         & 10\% & 0.21 & 0.71 & 0.73 & 0.41 & 0.40 & 0.55 \\
        Torus         & 25\% & 0.09 & 0.58 & 0.61 & 0.32 & 0.28 & 0.26 \\
        Treasury      & 5\%  & 0.22 & 0.71 & 0.38 & 0.88 & 0.33 & 0.46 \\
        Treasury      & 10\% & 0.14 & 0.91 & 1.14 & 0.62 & 0.66 & 0.90 \\
        Treasury      & 25\% & 0.11 & 0.60 & 0.62 & 0.71 & 0.47 & 0.58 \\
        \bottomrule
    \end{tabular}
\end{table}
\end{appendices}

\bibliography{main}

\end{document}